\ifdefined\pdfoutput\pdfoutput=1\fi
\documentclass[conference]{IEEEtran}
\usepackage[T1]{fontenc}  %
\usepackage{times}

\usepackage[numbers]{natbib}
\usepackage{multicol}
\usepackage{graphicx}
\usepackage{amsmath}    %
\usepackage{array}      %
\usepackage{booktabs}   %
\usepackage{capt-of}   %
\usepackage{xspace}    %
\usepackage[bookmarks=true]{hyperref}
\usepackage{xcolor}

\newif\ifanonymous
\anonymousfalse

\ifanonymous\hypersetup{pdfauthor={Anonymous}}\else\hypersetup{pdfauthor={Han Yang, Ziling Chen, Matteo Grimaldi,
  Tong Jian, Gregory R. Freeburn, Chuang Gan, Tao Yu, Saleh Nabi}}\fi
\hypersetup{pdftitle={Intent-Driven Shared Autonomy Enables In-Hand Manipulation in Dexterous Teleoperation}, pdfsubject={Dexterous teleoperation}, pdfkeywords={shared autonomy, dexterous teleoperation, in-hand manipulation, reinforcement learning}}

\newcommand{\methodname}{SAID\xspace}
\newcommand{\methodfullmarked}[1]{#1{S}hared #1{A}utonomy via #1{I}ntent #1{D}ecoding\xspace}
\newcommand{\methodfull}{\methodfullmarked{\textbf}}
\newcommand{\methodfullabs}{\methodfullmarked{\underline}}

\begin{document}

\makeatletter
\let\@oldmaketitle\@maketitle
\renewcommand{\@maketitle}{\@oldmaketitle
  \ifanonymous
    \vspace{-0.6em}
  \else   %
    \vspace{0.5em}
    {\centering\hypersetup{pdfborder={0 0 0}}%
     \href{https://hanyangclarence.github.io/said/}{\textcolor[HTML]{0072B2}{Project Page}}\par}
    \vspace{0.4em}
  \fi
  \begin{center}
    \includegraphics[width=\textwidth]{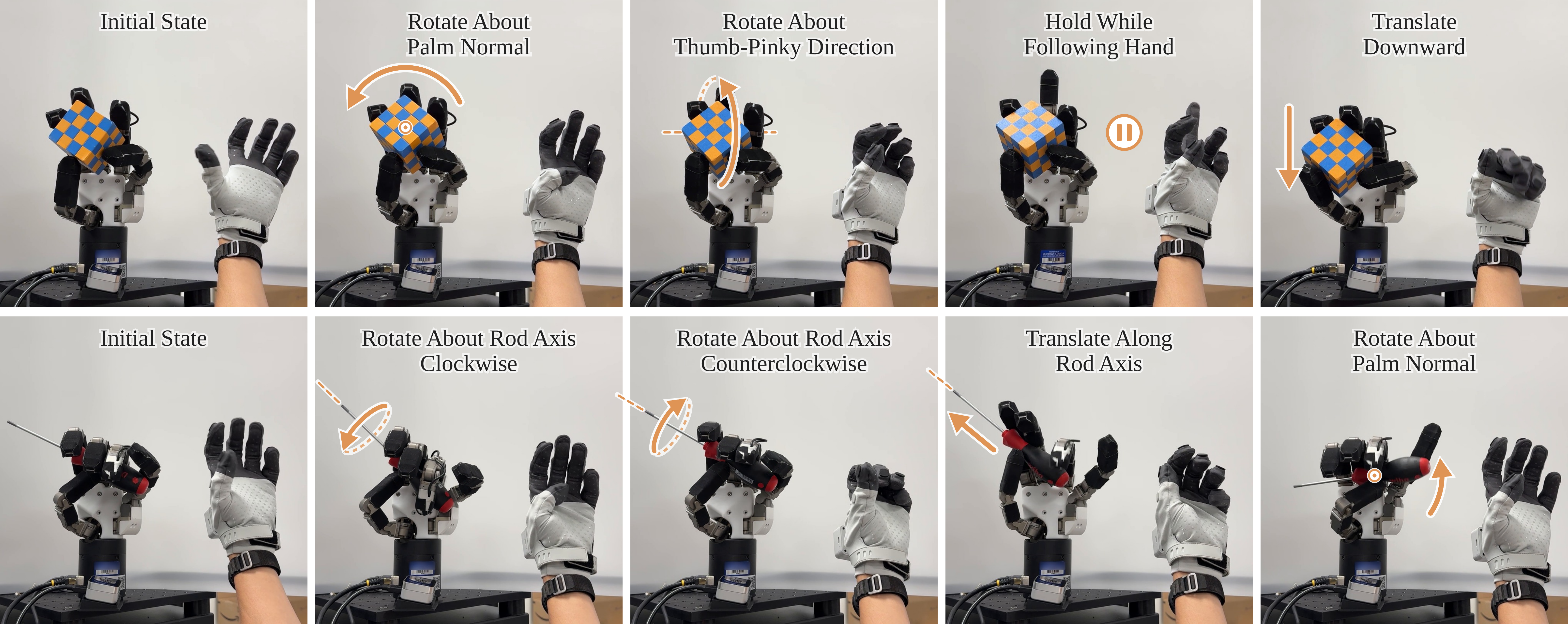}
  \end{center}
  \vspace{-0.9em}
  \captionof{figure}{With \methodname (\methodfull), dexterous teleoperation can perform diverse in-hand reorientation and translation motions on various object geometries, such as a cube (top row) or a screwdriver (bottom row), while also following the teleoperator's hand motion (top row, fourth image).
  }
  \label{fig:teaser}
  \vspace{0.8em}}
\makeatother

\title{Intent-Driven Shared Autonomy Enables\\In-Hand Manipulation in Dexterous Teleoperation}

\ifanonymous
\author{Author Names Omitted for Anonymous Review. Paper-ID 2208}
\else
\author{\authorblockN{Han Yang\textsuperscript{1,*}, Ziling Chen\textsuperscript{2},
Matteo Grimaldi\textsuperscript{2}, Tong Jian\textsuperscript{2},\\
Gregory R. Freeburn\textsuperscript{2}, Chuang Gan\textsuperscript{1}, Tao Yu\textsuperscript{2,\dag} and
Saleh Nabi\textsuperscript{2,\dag}}
\authorblockA{\textsuperscript{1}University of Massachusetts Amherst}
\authorblockA{\textsuperscript{2}Dexterous AI Group, Analog Devices, Inc.}}
\fi

\maketitle
\setcounter{figure}{1}   %
\ifanonymous\else
{\renewcommand{\thefootnote}{*}\footnotetext{Work done during Han Yang's internship at Analog Devices, Inc.}}
{\renewcommand{\thefootnote}{\dag}\footnotetext{Corresponding authors.}}
\fi

\begin{abstract}
In-hand manipulation, such as rotating or sliding a grasped object, is central to dexterous hands but is hard to demonstrate through teleoperation for real-world data. Without force feedback, the teleoperator cannot act reactively, and their finger motions do not carry over to a robot hand with a different morphology.
We ask whether the operator can instead specify only the desired manipulation intent through hand gestures while a learned controller coordinates the robot's fingers.
We propose \methodname (\methodfullabs), a teleoperation system that enables rotating, translating, and holding objects of different geometries within a robot hand.
An Intent Decoder reads the teleoperator's hand motion and predicts their intent as a command from a motion vocabulary, together with its speed.
A General Controller drives the robot hand to execute the command while following the teleoperator's hand motion. It is trained in simulation with reinforcement learning on hundreds of procedurally generated objects and distilled into a point-cloud-based student policy.
The system is plug-and-play, allowing the teleoperator to switch assistance on for in-hand manipulation and off to resume direct control.
We evaluated \methodname on 13 tasks that require in-hand manipulation of unseen real-world objects, with the robot hand both fixed on a table and mounted on a robot arm. The tasks ranged from flipping a cube to rotating and translating a hammer. \methodname succeeded in 88 of 130 trials, compared with 6 of 130 for direct kinematic teleoperation, showing that our system can significantly improve dexterity in teleoperation.
\end{abstract}

\IEEEpeerreviewmaketitle

\begin{figure*}[t]
  \centering
  \includegraphics[width=\textwidth]{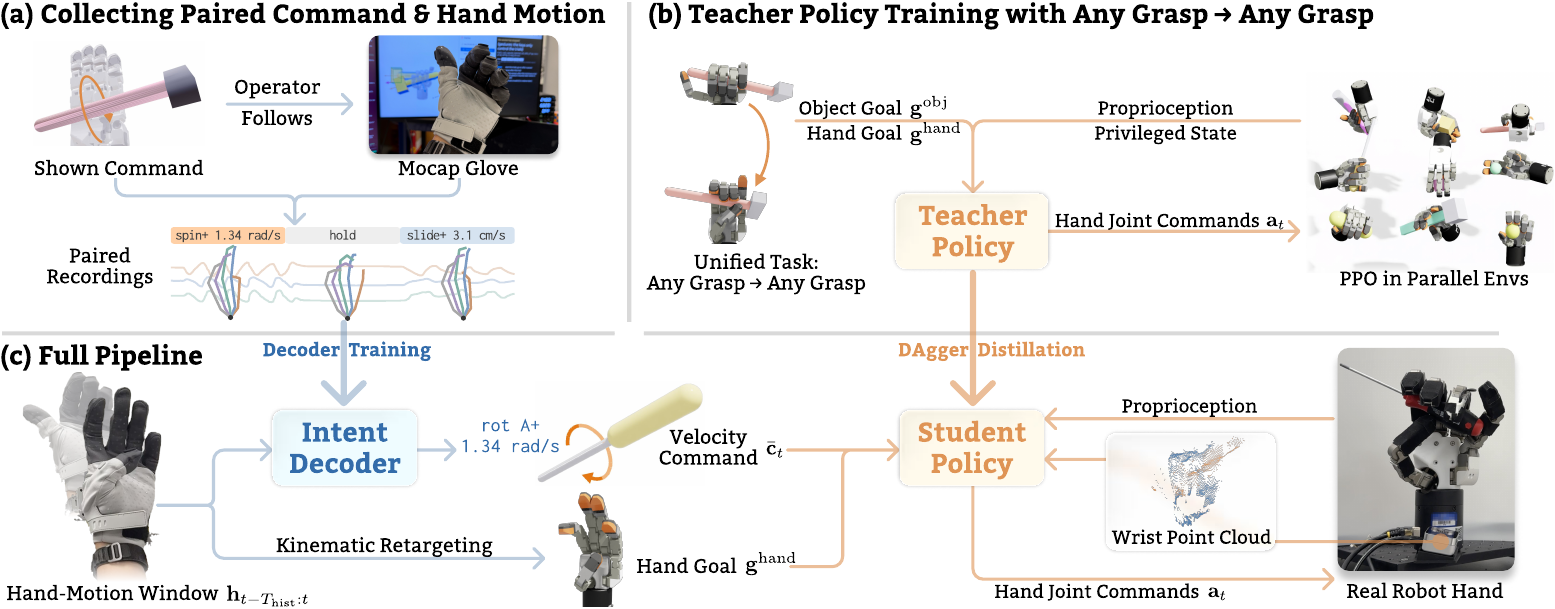}
  \caption{
  Pipeline overview. 
  \textbf{Training (top):} we record paired data of hand motion and object commands (a), 
  and train a teacher policy for the any-grasp-to-any-grasp task on procedurally generated objects (b).
  \textbf{Deployment (c):} the Intent Decoder, trained on the data from (a), 
  takes in the teleoperator's hand motion window and predicts the teleoperator's manipulation intent as a velocity command. 
  On the real hand, a student policy distilled from the teacher in (b) follows this command and the hand goal from kinematic retargeting.
  }
  \label{fig:pipeline}
\end{figure*}

\section{Introduction}
Real-world teleoperation remains the main source of supervision for dexterous hand policies, and the coverage of real data is essential. 
However, the dexterous motions that matter most are the hardest to teleoperate. In-hand reorientation and translation are part of everyday tasks such as turning an apple against a peeler, regrasping a hammer by its handle, or twirling a screwdriver.
A person performs these motions by feeling the object and adjusting their grip reactively. 
But a teleoperator has no such instant force feedback, and differences in hand morphology make the operator's finger movements harder to reproduce on the robot. Although kinematic retargeting works reliably for grasping and placing, in-hand manipulation remains slow and prone to dropping the object.

This motivates a \emph{shared-autonomy system} in which the operator specifies the desired object motion and a low-level controller determines how the robot's fingers produce it. To be practical for real data collection, such a system must meet three requirements. 
First, it must be \emph{plug-and-play}. Direct teleoperation already works well for tasks such as grasping a bottle, pressing a button or moving a mouse. The operator should be able to switch on assistance only when in-hand manipulation is needed. The system should therefore integrate with the existing teleoperation setup without requiring additional trackers, props, or instrumented objects.
Second, it must be \emph{versatile}. A single controller must support various rotations, translations, and sequences of their combinations, on diverse objects, without retraining for each skill or object.
Third, it must \emph{follow the teleoperator's hand}. The hand pose conveys intent beyond the desired object motion. For example, an operator holding an apple may extend a finger to press a button while keeping the apple steady.

A central challenge in shared autonomy is how to model the teleoperator's intent and deliver it to the low-level controller. 
DexterityGen~\cite{yin2025dexteritygen} guides a learned controller with the operator's fingertip motion, while DexTeleop-0~\cite{liu2026dexteleop0} and FOMO-Dex~\cite{yuan2026fomodex} correct the operator's commands with measured contact forces. But their low-level controllers are designed to maintain a stable grasp or react to contact, and they do not explicitly model the intent to manipulate the object or deliver it to the controller.
Other systems give the operator an explicit way to specify the intent. In IMCopilot~\cite{tang2026imcopilot}, the teleoperator uses foot pedals to select skills such as maintaining a grasp or rotating the object about an axis. The intent the operator can directly express is then limited to the skills assigned to the pedals.
TeleDexter~\cite{li2026teledexter} delivers the intent directly through a tracked object in the operator's hand. Its reliance on motion capture makes it harder to integrate into an existing teleoperation setup, and each new object requires a separately trained controller.

Our core observation is that \textbf{a teleoperator's empty-hand gestures have only limited expressiveness}. When an operator mimes an in-hand rotation, the gesture can look similar for a cube and a sphere, or for a 4~cm and an 8~cm object. The operator also cannot produce distinguishable motions for rotations about two nearby axes, nor encode an exact rotation angle.
The commands an empty hand can convey are partly symbolic: \emph{turn it this way},
\emph{slide it toward the fingertips}, \emph{faster}. We therefore model manipulation intent with a vocabulary of discrete motion types and a continuous speed for each movement.
A controller can see the object and handle how to move the fingers to produce the commanded motion and how to avoid dropping.
\textbf{Our core hypothesis is that hand motion alone can hardly convey finer-grained motion intent, and that the motion vocabulary, combined by the teleoperator, can still achieve diverse in-hand manipulation.}

Therefore, we present \methodname (\methodfull), which consists of two stages.
First, an Intent Decoder classifies the teleoperator's hand motion and regresses its velocity, modeling the teleoperator's intent as a velocity command to translate the object along a direction or rotate it about an axis.
Second, a General Controller is trained with reinforcement learning (RL) on hundreds of
procedurally generated compact and rod-shaped objects to fulfill every command type in the motion vocabulary, while also following the teleoperator's hand motion. This privileged policy is then distilled into a point-cloud-based student policy that can be deployed in the real world.
In the full pipeline, the General Controller follows both the velocity command from the Intent Decoder and the hand pose from kinematic retargeting of the teleoperator's hand.

In the task of in-hand reposing in simulation, we show that, with the teleoperator's active corrections and combinations of skills, our unprivileged student policy reaches random goal poses at the same success rate as a policy with privileged object pose, which is hard to acquire in the real world. In 13 real-world teleoperation tasks that require in-hand manipulation of unseen objects,  with the robot hand both fixed on a table and mounted on a robot arm, \methodname achieves a success rate of 88/130, while plain kinematic teleoperation achieves only 6/130.

In summary, our contributions are:
\begin{itemize}
  \item \methodname, a two-stage shared-autonomy system that enables diverse in-hand manipulation across objects in dexterous teleoperation, which is central to dexterous hands but hard to demonstrate.
  \item A new model of the teleoperator's manipulation intent as a motion vocabulary with speed, and an Intent Decoder that establishes an effective channel between the teleoperator and the low-level policy.
  \item Real-world experiments showing that \methodname transfers to a real hand and works with diverse unseen objects, significantly increasing dexterity in teleoperation.
\end{itemize}

\section{Related Work}
\label{sec:related}

\subsection{Reinforcement Learning for Dexterous Hands}
\textbf{In-hand reorientation and translation.} The most successful application of RL in simulation with sim-to-real
transfer to dexterous hands is in-hand reorientation, from reorienting a cube~\cite{openai2020learning,
openai2019solving, handa2023dextreme} to reorienting novel and complex shapes to any orientation~\cite{chen2023visual}.
Later work rotates objects about an axis while adapting to the object's properties from
proprioception~\cite{qi2022inhand} or using vision and touch~\cite{qi2023general, yin2023rotating, yang2024anyrotate},
and moves on to more complex tasks: spinning pens~\cite{wang2024lessons}, translating objects in hand with a tactile
skin~\cite{yin2025learning}, and reorienting objects by composing learned rotation skills~\cite{qi2025simple}. These
policies each master one kind of skill (a rotation about an axis, a translation, or a reorientation to a given target)
and do not demonstrate general capability.

\textbf{General policies across objects and goals.} Another line pursues more general policies trained with RL.
RL policies have learned to grasp thousands of diverse objects~\cite{wan2023unidexgrasp, lum2024dextrahg,
singh2024dextrahrgb, singh2025endtoend, agarwal2023dexterous}. In tracking kinematic hand--object
trajectories~\cite{liu2024quasisim, li2025maniptrans, chen2024object, mandi2025dexmachina, lum2025crossing}, methods
such as DexTrack~\cite{liu2025dextrack}, HOT~\cite{yu2025learning} and DexTaG~\cite{yang2026dextag} also train one
general policy that tracks multiple references and generalizes to unseen ones.
DexterityGen~\cite{yin2025dexteritygen}
pretrains dexterous primitives such as in-hand rotation and translation into a foundation controller,
Dex4D~\cite{kuang2026dex4d} trains an anypose-to-anypose policy conditioned on point tracks,
SimToolReal~\cite{kedia2026simtoolreal} trains one object-centric policy to move procedurally generated tool-like
objects to random goal poses, and Play2Perfect~\cite{lum2026play2perfect} pretrains a hand on open-ended play with
diverse objects and goals. Our teacher follows this direction: trained on procedurally generated objects with random
hand--object goal poses, it learns general and diverse in-hand manipulation skills, so that it applies widely in
teleoperation.

\subsection{Shared Autonomy in Teleoperation}
\textbf{Shared autonomy.} Shared autonomy combines the operator's input with autonomous assistance. Classic methods
predict the operator's goal among known candidates and blend or optimize their assistance toward
it~\cite{dragan2013policy, javdani2015shared, javdani2018shared}, while learned copilots correct the operator's actions
without an explicit goal~\cite{reddy2018shared, schaff2020residual, yoneda2023noise} or map low-dimensional inputs to
high-dimensional robot motion~\cite{losey2020controlling}. More recent systems predict pick-and-place goals from the
operator's hand motion~\cite{oh2021system, kim2026ahead}, infer task-level intents with vision--language
models~\cite{liu2025casper}, or train residual copilots in simulation~\cite{sha2026efficient}. These methods assist
the arm toward a goal, whereas we assist in-hand manipulation, with an intent decoded from the operator's fingers.

\textbf{Dexterous teleoperation without force feedback.} Dexterous teleoperation maps the operator's hand to the robot
hand through vision or a glove~\cite{handa2020dexpilot, qin2023anyteleop, ding2025bunny}. Without force feedback,
contact-rich and in-hand tasks remain difficult~\cite{handa2020dexpilot, naughton2024respilot}: in-hand motions have
been teleoperated with residual retargeting and a foot pedal that couples the fingertips~\cite{naughton2024respilot},
with a compliant hand that matches the human hand~\cite{junge2025adapt}, or with the operator managing the grasp's
stability at the cost of fatigue~\cite{wen2025dexterous}.

\textbf{Learned assistance for dexterous teleoperation.} Michelman and Allen~\cite{michelman1994shared} already let the
operator command the grasped object's motion, which the hand executed with hand-coded rotation and translation
primitives. Recent controllers refine or correct the operator's fingertip commands~\cite{yin2025dexteritygen,
wan2026dexflex, liu2026dexteleop0, yuan2026fomodex}, switch to pre-trained skills or an autonomous
policy~\cite{tang2026imcopilot, zhao2026nestdex, cui2025endtoend}, take the intended object motion from a tracked
object in the operator's hand~\cite{wang2024realtime, li2026teledexter}, or infer a twist axis from the operator's
pinch~\cite{lee2026dextwist}. We follow Michelman and Allen's division of labor with learned components: the Intent
Decoder reads the intended object motion from the operator's finger motion, and an RL controller executes it on free
objects in the hand and is switched on only when needed.

\section{Method}
\label{sec:method}
\methodname consists of two parts (Fig.~\ref{fig:pipeline}).
The \textbf{Intent Decoder} reads the teleoperator's hand
motion from a data glove and predicts a command from a discrete motion vocabulary.
The \textbf{General Controller} then drives the
robot hand from proprioception and a wrist-camera point cloud to fulfill the command,
while following the
teleoperator's retargeted hand pose.
The system is designed around the observation that a teleoperator's hand motion conveys only
coarse intent, such as which way to turn or slide the object and how fast, but not the exact axis or angle, nor how
each finger should move on a particular object. The decoder therefore extracts only what the hand can reliably express.
Combined over time by the teleoperator, the commands can still produce diverse in-hand pose changes.
When \methodname is switched on in the real world, the General Controller executes the velocity command predicted by
the Intent Decoder while also following the joint angles kinematically retargeted from the teleoperator's hand pose.
When it is switched off, the robot hand directly follows plain kinematic retargeting.

\subsection{Intent Decoder}
\subsubsection{Motion Vocabulary}
\label{sec:vocab}
We classify common in-hand rigid objects into two types: \emph{compact} objects, whose aspect ratio is at most 1.3,
such as cubes and spheres, and \emph{rods}, whose aspect ratio is at least 3, such as hammers and
screwdrivers. We classify common in-hand motions into two types as well. \emph{Continuous} motions can go on
for as long as the teleoperator commands them, such as rotations of a compact object and a rod's spin about and slide
along its own axis. \emph{One-time} motions move the object by a bounded amount within the hand, such as translations
of a compact object in the palm plane and a rod's pivot about the palm normal. A \emph{hold} keeps the object still.
Our motion vocabulary covers both types of motion on both types of objects.

\begin{figure}[t]
  \centering
  \includegraphics[width=\columnwidth]{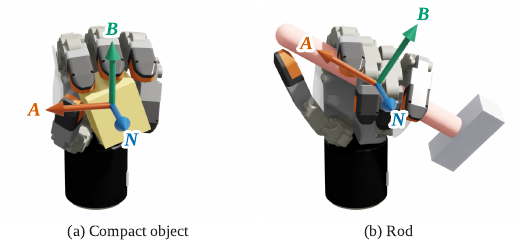}
  \caption{The unified frame $(N, A, B)$ shared by all commands. $N$ is the palm normal, pointing out of the palm, and $B = A \times N$. For a compact
  object (a), $A$ points toward the thumb and $B$ toward the fingertips. For a rod (b), $A$ is the rod's axis projected to the palm plane, pointing
  toward the thumb side, and $B$ is perpendicular to the rod in the palm plane.}
  \label{fig:vocab_axes}
\end{figure}

We design a unified frame $(N, A, B)$ that all motion commands share (Fig.~\ref{fig:vocab_axes}). $N$ is the palm normal,
pointing out of the palm, and $B = A \times N$ lies in the palm plane for both object types. For a compact object, $A$
is fixed in the wrist frame, pointing toward the thumb, and $B$ points toward the fingertips.
For a rod, $A$ is the rod's axis projected to the palm plane, pointing toward the thumb
side, and $B$ is perpendicular to the rod in the palm plane. A rod's spin and pivot are then rotations about $A$ and
$N$, and its slide is a translation along $A$. Based on this representation, we design \textbf{10 primitive motion types:
a hold, a rotation about $\pm N$, $\pm A$ or $\pm B$, a translation in the palm plane in a direction $\psi$ measured from
$A$ toward $B$, and a push and a pull, which translate the object along $N$.}
All motion types except the translation in the palm plane can be represented by the angular or linear velocity along a single axis of
the unified frame (a hold by none). Combined over time, these commands cover most of the in-hand manipulation we
target, such as rotating an apple or using a hammer or a screwdriver.

We then define a \emph{velocity command} to model the teleoperator's intent: a motion type with a speed $s$
in the $(N, A, B)$ frame, and a direction $\psi$ for a translation. We represent it as a twist
$(\boldsymbol{\omega}, \mathbf{v}) = (\omega_N, \omega_A, \omega_B, v_N, v_A, v_B)$ in that frame: a rotation sets one angular rate to $\pm s$, a
translation sets $(v_A, v_B) = s(\cos\psi, \sin\psi)$, a push or a pull sets $v_N = \pm s$, and a hold is zero.
The controller then receives this command, resolves $A$ and $B$ on the object it
perceives, since they differ between object types, and moves the object to follow the commanded twist.
More details are in Appendix~\ref{app:vocab}.

\subsubsection{Intent Decoder}
\label{sec:decoder}
At time $t$,
the Intent Decoder (Fig.~\ref{fig:pipeline}(c)) takes in a window of the teleoperator's recent hand motion,
$\mathbf{h}_{t - T_{\mathrm{hist}} : t}$, where $T_{\mathrm{hist}}$ is the window length, and outputs a velocity command $\mathbf{c}_t$.
It classifies the motion type $m_t$ among the 10 types of the vocabulary and regresses its
velocity: a log speed for each motion family (rotations, translations, and pushes and pulls) and, for a translation, the direction $\psi_t$ as
$(\cos\psi_t, \sin\psi_t)$. It is trained with a cross-entropy loss on the motion type, a squared error on the log
speed of the true motion's family, and $1 - \cos$ of the direction error. The predicted motion type $m_t$, its family's
speed $s_t$ and the direction $\psi_t$ can be converted to the velocity command
$\mathbf{c}_t = (\boldsymbol{\omega}_t, \mathbf{v}_t)$ in the $(N, A, B)$ frame.

To acquire the training data, the most direct way is to pair each motion type with the hand motion a teleoperator
makes for it. As in Fig.~\ref{fig:pipeline}(a), a recorder shows a scripted sequence of vocabulary motions on a
simulated object, each at a given speed, and the teleoperator follows along with the glove. The teleoperator gestures
in the air rather than holding a similar object: we observe that the hand moves very differently with and without an
object in it, and in real teleoperation the teleoperator's hand is empty, so the training data must be recorded the
same way. The recordings cover continuous motions at varied speeds, motions interleaved with holds, direct switches
between motions, and finger movements that are not commands, which are labeled as holds. In total,
we recorded 3.6~h of labeled hand motion.

We adopt a lightweight 1-D convolutional network as the architecture of the Intent Decoder,
with an MLP head that predicts the motion type and velocity over the input window $t - T_{\mathrm{hist}} : t$.
The prediction at $t$ gives $\mathbf{c}_t$, and the older ones serve
as auxiliary targets during training. We train it with each label aligned to the teleoperator's own hand, and with augmentations
that vary the pace of the hand motion and add sensor noise and calibration drift (Appendix~\ref{app:decoder}).

We observe that at the beginning of each motion, the predictions are less accurate and less
confident, since the decoder has not yet seen a complete hand motion. 
We therefore design a \emph{latching rule} that turns the
predictions $\mathbf{c}_t$ into a reliable and consistent latched command $\bar{\mathbf{c}}_t$.
The overall idea is to accumulate multiple predictions before committing to a command,
and to allow a limited correction after committing.
At inference, the decoder runs at 30~Hz.
A motion starts when
four consecutive predictions agree on its type, and stops as soon as one prediction
gives a hold command.
Right after a start, the motion may change once, when two predictions in a row name another type. Otherwise
$\bar{\mathbf{c}}_t$ is held for a chunk of $H = 64$ control steps (about 1~s) and then refreshed with the latest prediction.
At step $H/2$, it is refreshed early if the prediction has changed its type, or its speed or direction beyond a
tolerance. A start or a stop, the transition between a hold and a motion, also refreshes
it immediately. More details are in Appendix~\ref{app:decoder}.

\subsection{General Controller}
\subsubsection{Teacher Policy}
We train the controller on a pool of 256 procedurally generated objects, built from
primitive shapes. Half are compact objects and half are rods, as defined in Sec.~\ref{sec:vocab}.
For each object, we synthesize a grasp bank of up to
2048 random grasps of the Tesollo DG-5F hand with Dexonomy~\cite{chen2025dexonomy}.

The teacher policy $\pi_{\text{teacher}}$ learns general in-hand dexterity on an any-grasp-to-any-grasp task (Fig.~\ref{fig:pipeline}(b)). Each
episode starts from a random bank grasp, with the hand tilted to a random orientation, so that the policy learns to
handle different wrist poses during teleoperation. The teacher then receives a goal
$\mathbf{g} = (\mathbf{g}^{\mathrm{obj}}, \mathbf{g}^{\mathrm{hand}})$, where $\mathbf{g}^{\mathrm{obj}}$ is the object goal and $\mathbf{g}^{\mathrm{hand}}$ is the hand
goal. The object goal moves the object's current pose by one motion of the vocabulary, with a random type and amount.
The hand goal is the joint
configuration of a bank grasp whose object pose is among the 8 nearest to $\mathbf{g}^{\mathrm{obj}}$, so that every goal is a
transition from one grasp to another under the command. Each goal is paced over $H = 64$ control steps and
counts as reached when, after these $H$ steps, the object is within 0.1~rad and 1~cm of its goal and every fingertip within
3~cm (6~cm for the thumb) of the hand goal. A new goal is then sampled from the object's current pose, so goals
chain through the full episode.

The teacher observes proprioception, the gravity direction, and privileged information including the object's state, a
descriptor of its shape, and contact forces.
It also observes the object and hand goals, and a phase $\min(\tau / H, 1)$, where $\tau$ is the number of
steps since the current command started.
The rewards fall into two groups. The \emph{object group} rewards the object for moving toward its goal $\mathbf{g}^{\mathrm{obj}}$,
with bonuses for reaching the goal on time,
together with regularization terms such as an action-rate penalty and an object-acceleration penalty.
The \emph{hand group} rewards joints and fingertips close to the hand goal $\mathbf{g}^{\mathrm{hand}}$, but only in the second half
of each goal's $H$ steps. This is because the finger motion that moves the object often differs from the hand goal, so
ramping in the hand rewards lets the policy explore more freely.
With a single critic over all the rewards, we find it hard to balance tracking the object and tracking the
hand: raising one group's weights often strongly affects the other group's tracking quality.
We therefore train with decoupled PPO, a multi-critic variant of PPO~\cite{schulman2017ppo} as in~\cite{zargarbashi2024robotkeyframing,
vijayan2025multicritic}: a GRU actor with one critic per reward group.
Each critic learns the return of its own
group's reward, and the two groups' advantages,
$\hat{A}^{\mathrm{obj}}_t$ and $\hat{A}^{\mathrm{hand}}_t$, are estimated with
GAE~\cite{schulman2016gae}, each from its group's reward and its own critic.
They are normalized separately and mixed
with a fixed hand weight $w = 0.3$ into the advantage that PPO uses,
\begin{equation}
  \hat{A}_t = \mathrm{norm}\big((1 - w)\, \mathrm{norm}(\hat{A}^{\mathrm{obj}}_t) + w\, \mathrm{norm}(\hat{A}^{\mathrm{hand}}_t)\big),
  \label{eq:mix}
\end{equation}
where $\mathrm{norm}(\cdot)$ standardizes over the rollout, so that the hand group's share of the advantage follows
$w$ rather than the reward scales. The policy runs at 60~Hz and outputs position targets for the hand's 20 joints, with the simulation at
120~Hz. The teacher trains with 10{,}240 parallel environments for 40k
iterations, with randomized delay, friction, object mass and joint gains.
More details are in Appendix~\ref{app:teacher}.

\subsubsection{Student Policy}
The teacher is commanded by goal poses, which we find easier to train with. The student policy $\pi_{\text{student}}$, however, is commanded by
\textbf{velocity}: the Intent Decoder's latched velocity command $\bar{\mathbf{c}}_t$.
The reason is latency. The decoder can always decode the
velocity the teleoperator is commanding right now, whereas a goal pose would only be known once the teleoperator's
hand has shown where the object should go, which adds an intrinsic delay to every command. The idea is similar to
ExtremControl~\cite{xiong2026extremcontrol}, where velocity feedforward makes humanoid teleoperation far more
responsive than position targets alone.

We distill $\pi_{\text{teacher}}$ into $\pi_{\text{student}}$ with DAgger~\cite{ross2011dagger}. The student
is commanded by $(\bar{\mathbf{c}}_t, \mathbf{g}^{\mathrm{hand}})$, the latched velocity command and hand goal, which are
refreshed every $H/2$ or $H$ steps (Sec.~\ref{sec:decoder}). To let a goal-conditioned teacher supervise a velocity command, each command becomes a sliding goal for the
teacher: a pose that moves along the commanded motion at the commanded velocity, so that the teacher follows the
commanded pace instead of rushing to a far goal. The commands come from a synthetic teleoperator that mimics a
real one, issuing holds, one-time and continuous motions, and direct switches with realistic timing and decoder-like
errors.

The student observes an 8-step history of proprioception, the gravity direction, the velocity command $\bar{\mathbf{c}}_t$ with its phase $\tau / H$, the hand goal
$\mathbf{g}^{\mathrm{hand}}$, and a 512-point cloud from the wrist-mounted RealSense D405
camera. The cloud is rendered at the real camera's intrinsics and mount pose with a depth-noise model fitted to the
real camera, and is encoded by a PointNet-style network~\cite{qi2017pointnet}. After 5k iterations of DAgger, we
fine-tune the student with hybrid RL, following LUCID~\cite{gupta2026lucid}: PPO on the teacher's rewards, with
critics initialized from the teacher's, plus a behavior-cloning loss toward the teacher with a decaying weight.
More details are in Appendix~\ref{app:student}.

\subsection{Pipeline Integration}
\label{sec:integration}
The Intent Decoder and the General Controller integrate into our full pipeline (Fig.~\ref{fig:pipeline}(c)):
the Intent Decoder predicts $\mathbf{c}_t$ from $\mathbf{h}_{t - T_{\mathrm{hist}} : t}$ and latches it into $\bar{\mathbf{c}}_t$, kinematic
retargeting~\cite{qin2023anyteleop} gives $\mathbf{g}^{\mathrm{hand}}$ from $\mathbf{h}_t$, and both $\bar{\mathbf{c}}_t$ and
$\mathbf{g}^{\mathrm{hand}}$ feed into $\pi_{\text{student}}$. This integration raises three problems.

\textbf{Consistency of the hand and object commands.} During training, $\mathbf{g}^{\mathrm{hand}}$ is sampled from a bank of
physically plausible grasps according to how the object moves under $\bar{\mathbf{c}}_t$, but in the full pipeline,
$\mathbf{g}^{\mathrm{hand}}$ and $\bar{\mathbf{c}}_t$ come from two separate sources and need not agree. To resolve this, 40\% of
the training goals are taken from the Intent Decoder's recordings (Sec.~\ref{sec:decoder}): a recorded command as the
object goal and the teleoperator's retargeted hand pose at its end as the hand goal.
The controller thus learns to follow the imperfect goals that appear in real teleoperation.

\textbf{Switching the shared autonomy.} We simply use the space bar of a keyboard to turn the policy on and off.
For bimanual teleoperation in the future, a foot pedal can replace it. When switched on, $\pi_{\text{student}}$ starts
from the current hand state with a hold command. When the policy is switched off, the robot hand follows kinematic retargeting again.

\textbf{Grasp at the switch.} At the moment of the switch, the teleoperator's grasp is usually very tight: the
retargeted joint targets squeeze into the object beyond the measured joint angles. Simple physically plausible
grasps, such as Dexonomy's~\cite{chen2025dexonomy}, are not tight enough, so a policy trained only from them often
drops the object when it is switched on. We therefore synthesize many grasps that mimic the squeeze of real
teleoperation, add them to the grasp bank, and use them to initialize the training episodes.

\section{Experiments}
\label{sec:experiments}
\textbf{Setup.} We evaluate \methodname on a real Tesollo DG-5F hand and in simulation.
In the real experiments, we use the hand both fixed on a mount and attached to a Franka arm,
with a RealSense D405 as the wrist camera,
and the teleoperator controls the hand with a Manus glove.
In simulation, the same pipeline runs in Isaac Lab,
with a teleoperator in the loop for the interactive tasks,
and the policies are evaluated on procedurally generated objects.
Our experiments aim to answer the following questions:
\begin{enumerate}
  \item[\textbf{Q1:}] Does \methodname help in real-world teleoperation tasks that require in-hand manipulation?
  \item[\textbf{Q2:}] Is discretizing in-hand motion into a vocabulary a reasonable choice, and is the vocabulary
  comprehensive?
  \item[\textbf{Q3:}] What is a good design for the Intent Decoder?
  \item[\textbf{Q4:}] Does training on more objects make the task harder or affect learning, for example by making the
  controller worse on each single object?
  \item[\textbf{Q5:}] Does the decoupled PPO design help?
\end{enumerate}

\begin{figure*}[t]
  \centering
  \includegraphics[width=\textwidth]{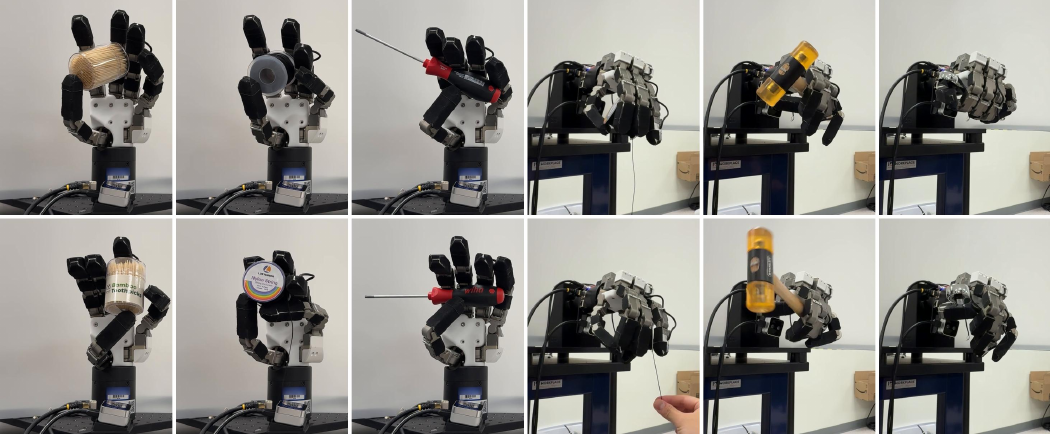}
  \caption{Examples of the real-world experiments with the fixed hand: in-hand manipulation tasks such as
  reposing diverse objects and retracting a string onto its coil (column 4). The top row shows the initial grasp
  and the bottom row the final grasp.}
  \label{fig:exp1_qual}
\end{figure*}

\subsection{Exp.~1: Real-World Experiment}
We evaluate the full pipeline in real dexterous teleoperation, with the hand both attached to an arm and fixed on a
mount. The former focuses on the integration of the full system, and the latter on real-world dexterity.
With the arm, we design three tasks: picking up an apple, turning it by 360$^\circ$ and placing it; picking up a hammer, adjusting
its pose, using it and placing it; and picking up a screwdriver, fastening a screw with it and placing it.
With the fixed hand, we design 10 tasks that require rich in-hand manipulation, such as reposing objects or
retracting a nylon string onto its coil, five with the hand upright and five with it facing down.
Some examples are in Fig.~\ref{fig:exp1_qual}, and Appendix~\ref{app:real} shows one rollout of each task.
We compare against kinematic teleoperation, implemented with the dex-retargeting library of AnyTeleop~\cite{qin2023anyteleop}.
For each task and method, we run 10 episodes and count the episodes in which the task is completed.
Appendix~\ref{app:exp1} gives each task's protocol and how we judge success.

\begin{table}[t]
  \centering
  \caption{Real-world teleoperation (Q1): successful episodes out of 10 per task and method.}
  \label{tab:real}
  \small
  \setlength{\tabcolsep}{4pt}
  \begin{tabular}{@{}llcc@{}}
    \toprule
    & & \multicolumn{2}{c}{Successes $\uparrow$} \\
    \cmidrule(lr){3-4}
    Object & Task & \methodname & Kinematic \\
    \midrule
    \multicolumn{4}{@{}l}{\emph{Hand on the arm}} \\
    \quad Apple & pick, turn 360$^\circ$, place & \textbf{10/10} & 3/10 \\
    \quad Hammer & pick, repose, use, place & \textbf{6/10} & 2/10 \\
    \quad Screwdriver & pick, fasten screw, place & \textbf{4/10} & 0/10 \\
    \midrule
    \multicolumn{4}{@{}l}{\emph{Fixed hand, upright}} \\
    \quad Cube & flip 180$^\circ$ & \textbf{10/10} & 0/10 \\
    \quad Toothpick tube & logo to front, upright & \textbf{6/10} & 0/10 \\
    \quad String coil & logo to front, upright & \textbf{8/10} & 0/10 \\
    \quad Screwdriver & logo to front, horizontal & \textbf{6/10} & 0/10 \\
    \quad Marker & logo to front, horizontal & \textbf{4/10} & 1/10 \\
    \midrule
    \multicolumn{4}{@{}l}{\emph{Fixed hand, palm down}} \\
    \quad Sphere & flip 180$^\circ$ & \textbf{10/10} & 0/10 \\
    \quad Toothpick tube & logo down & \textbf{7/10} & 0/10 \\
    \quad String coil & reel in string against a pull & \textbf{8/10} & 0/10 \\
    \quad Hammer & turn 180$^\circ$, slide to end & \textbf{5/10} & 0/10 \\
    \quad Socket wrench & socket head down & \textbf{4/10} & 0/10 \\
    \midrule
    \multicolumn{2}{@{}l}{Hand on the arm, all} & \textbf{20/30} & 5/30 \\
    \multicolumn{2}{@{}l}{Fixed hand, all} & \textbf{68/100} & 1/100 \\
    \bottomrule
  \end{tabular}
\end{table}

Table~\ref{tab:real} shows the results.
With the fixed hand, \methodname completes 68 of the 100 episodes,
while kinematic teleoperation completes only one.
\methodname has a higher success rate on all 10 tasks,
and the same rate upright and palm down,
consistent with its training at random hand orientations.
On the eight tasks with everyday objects, which the controller never saw in training and which differ from the
training objects in weight and center of mass, it still succeeds in 48 of 80 episodes.
Without force feedback, the teleoperator cannot react to the changing contacts that in-hand
manipulation requires, so kinematic teleoperation almost always fails.
With the arm, \methodname completes the three tasks in 20 of 30 episodes, against 5 for kinematic
teleoperation, and has a higher success rate on each task.
This demonstrates that \methodname can work as a plug-and-play module in a teleoperation system,
allowing for extra dexterity when the task requires in-hand manipulation, and otherwise letting the teleoperator control the hand directly.

\subsection{Exp.~2: Motion Vocabulary}
We validate the design of our motion vocabulary with two experiments: whether it can be finer, and whether the current
vocabulary is comprehensive enough.

\begin{table}[t]
  \centering
  \caption{Gesture resolution (Q2): the prediction accuracy of the Intent Decoder
  against the number of commands in the vocabulary and the minimum spacing of its axes.}
  \label{tab:resolution}
  \small
  \setlength{\tabcolsep}{4pt}
  \begin{tabular}{@{}lccc@{}}
    \toprule
    Vocabulary & Commands & Min. axis spacing & Accuracy $\uparrow$ \\
    \midrule
    Full vocabulary & 10 & 90$^\circ$ & 94.7\% \\
    \midrule
    \multicolumn{4}{@{}l}{\emph{Rotations only}} \\
    \quad 3 axes & 6 & 90$^\circ$ & 94.2\% \\
    \quad 5 axes, $A$--$B$ & 10 & 45$^\circ$ & 74.3\% \\
    \quad 5 axes, $N$--$B$ & 10 & 45$^\circ$ & 76.8\% \\
    \quad 7 axes & 14 & 45$^\circ$ & 58.7\% \\
    \bottomrule
  \end{tabular}
\end{table}

\textbf{Gesture resolution.} The rotation axes of the current vocabulary are 90$^\circ$ apart.
To test whether a finer vocabulary is possible,
we add the four axes 45$^\circ$ between them in the $A$--$B$ and $N$--$B$ planes, 
which gives 8 additional rotation commands, counting both directions.
We then record the teleoperator's hand motion for those additional rotations,
and train the Intent Decoder with the same recipe to classify 
(1) the 6 original rotation commands, 
(2) the 6 original plus 4 new rotation commands from the $A$--$B$ or the $N$--$B$ plane, and 
(3) all 6 original plus 8 new rotation commands, for a total of 14.
Another baseline is the deployed Intent Decoder, which classifies the 10 commands of the full vocabulary. 
The results are in Table~\ref{tab:resolution}.
We can observe that
(1) when the minimum spacing between the rotation axes shrinks from 90$^\circ$ to 45$^\circ$,
the accuracy drops from 94.2\% to 74.3\% and 76.8\%,
(2) when the number of commands increases from 6 to 14, the accuracy drops further to 58.7\%, and
(3) comparing the 10-command vocabularies shows that the accuracy drop is not due to more classes, 
but to the finer axes and closer gestures.
More details are in Appendix~\ref{app:exp2_res}.

\textbf{Vocabulary sufficiency.}
To test whether the current vocabulary is comprehensive enough, we design a
reorientation task in Isaac Lab:
we randomly sample reachable goal poses of the object,
and the teleoperator reorients the object with the pipeline to reach the goal,
watching the object and giving commands continuously.
We choose six
objects of different sizes and geometries and sample 30 goals for each.
A trial succeeds when the object reaches within
30$^\circ$ and 2~cm of its goal.
We compare our full pipeline with (1) the same controller with keyboard input, where
the teleoperator presses keys to give the same velocity commands, and
(2) a TeleDexter-style~\cite{li2026teledexter}
goal-pose baseline, which is trained to reach a given goal object pose, with and without privileged object pose
information from the simulation. All conditions have the same simulated sensor noise and delays.
More details are in Appendix~\ref{app:exp2_suff}.

\begin{table}[t]
  \centering
  \caption{Vocabulary sufficiency (Q2): reorientation to random goals in simulation, six objects with 30 goals each.}
  \label{tab:vocab}
  \small
  \setlength{\tabcolsep}{4pt}
  \begin{tabular}{@{}llcc@{}}
    \toprule
    Method & Object pose & Success $\uparrow$ & Time to success $\downarrow$ \\
    \midrule
    \methodname, glove & N/A & 85\% & 6.6~s \\
    \methodname, keyboard & N/A & 85\% & 9.5~s \\
    Goal-pose & privileged & 87\% & 0.8~s \\
    Goal-pose & N/A & 11\% & 1.7~s \\
    \bottomrule
  \end{tabular}
\end{table}

Table~\ref{tab:vocab} shows the results, with the median time to success. We find that:
(1) With either input, \methodname reaches random goals as often as the goal-pose baseline with privileged object pose, which is hard to acquire in
the real world.
Without this privileged information, the goal-pose baseline cannot perceive the object's exact pose and
rarely reaches the goal.
This shows that, by combining the motions of the vocabulary, \methodname can repose objects to random goals at a
high success rate.
It further shows the value of shared autonomy:
the human's observation and correction can make up for the lack of privileged object pose in completing difficult
tasks.
(2) Although the glove and the keyboard reach the goal equally often, the glove
reaches it faster, without a second hand to press keys. This makes our system
applicable to bimanual teleoperation, where no hand is free to give commands and they can only come from hand motion.

\subsection{Exp.~3: Intent Decoder Design}
Given the paired data of hand motion and vocabulary motions,
we now examine which design of the Intent Decoder works best.
We compare three designs trained on the same recordings:
(1) our structured decoder, which classifies the motion
type and regresses its speed and direction;
(2) a continuous decoder with the same network and training, which
regresses the object's 6-D twist directly and snaps it to the nearest vocabulary command,
since the controller only knows the vocabulary; and
(3) an implicit design without a decoder, where the student takes the last 1.4~s of the
teleoperator's hand motion directly as its command input during distillation.
To evaluate each design in the full pipeline, we replay 262
held-out recordings (40~min) in simulation:
the Intent Decoder takes in the recorded hand motion and gives commands to drive the
controller. We measure the rotation/translation progress, i.e.,
the object's actual travel distance over the distance commanded by the motion vocabulary in the recording,
and the drop rate.
All designs use the student after RL fine-tuning, with the same recordings, starting states and seeds.
More details are in Appendix~\ref{app:exp3}.

\begin{table}[t]
  \centering
  \caption{Intent Decoder design (Q3): held-out hand motion replayed through the full pipeline in simulation, with
  the RL fine-tuned student. Progress is the share of the commanded travel, holds are the hold commands that end at
  their goal pose, and drops are counted per 600 control steps (10~s).}
  \label{tab:decoder}
  \small
  \setlength{\tabcolsep}{4pt}
  \begin{tabular}{@{}lcccc@{}}
    \toprule
    & \multicolumn{2}{c}{Progress $\uparrow$} & & \\
    \cmidrule(lr){2-3}
    Decoder & Rotation & Translation & Holds $\uparrow$ & Drops $\downarrow$ \\
    \midrule
    Structured (ours) & \textbf{0.63} & \textbf{0.47} & 39\% & 0.21 \\
    Continuous & 0.57 & 0.43 & 41\% & 0.19 \\
    Implicit & 0.52 & 0.38 & \textbf{49\%} & \textbf{0.14} \\
    \bottomrule
  \end{tabular}
\end{table}

Table~\ref{tab:decoder} shows the results.
Given the same data, the decoder design has a limited effect, and higher
progress usually comes with a higher drop rate: the structured decoder makes the most progress and drops the most,
while the implicit design makes the least progress but holds best and drops the least.
We choose the structured design
for two reasons: (1) it makes the most progress, and (2) its output, a motion type with a speed and a direction, is
interpretable and easy to visualize for the teleoperator.

\subsection{Exp.~4: Number of Training Objects}
We train a single policy on hundreds of objects.
This experiment examines whether training on more objects degrades
the policy, and whether one policy per object, a common practice in RL, is necessary.
We train four teachers with the
same recipe on nested pools of 64, 128, 256 and 512 objects,
where each pool contains the smaller ones and is half
compact objects and half rods, for the same 22k-iteration budget.
We then evaluate all four teachers in
the any-grasp-to-any-grasp task on the 64 objects that every pool contains, and report the
arrivals at the object goal, the drops, and the arrivals per drop (Table~\ref{tab:pool}).
An arrival needs the object within 0.1~rad and 1~cm of its goal and every fingertip within 3~cm (6~cm for the
thumb) of the hand goal.
More details are in Appendix~\ref{app:exp45}.

\begin{table}[t]
  \centering
  \caption{Number of training objects (Q4): teachers trained on 64 to 512 objects, evaluated on the 64 training
  objects they all share. Arrivals and drops per 600 control steps (10~s), $\pm$ bootstrap standard error over
  objects.}
  \label{tab:pool}
  \small
  \setlength{\tabcolsep}{3pt}
  \begin{tabular}{@{}cccc@{}}
    \toprule
    Training objects & Arrivals $\uparrow$ & Drops $\downarrow$ & Arrivals per drop $\uparrow$ \\
    \midrule
    64 & 4.29 $\pm$ 0.09 & 0.116 $\pm$ 0.010 & 37.0 $\pm$ 3.9 \\
    128 & 4.00 $\pm$ 0.08 & 0.098 $\pm$ 0.008 & 41.0 $\pm$ 4.0 \\
    256 & 3.98 $\pm$ 0.08 & 0.099 $\pm$ 0.009 & 40.3 $\pm$ 4.2 \\
    512 & 4.06 $\pm$ 0.07 & 0.119 $\pm$ 0.008 & 34.0 $\pm$ 2.7 \\
    \bottomrule
  \end{tabular}
\end{table}

We find no consistent tendency that training on more objects makes the task harder and degrades performance.
Across
the four pools, neither the arrivals, the drops nor the arrivals per drop rise or fall steadily: the 64-object teacher
makes about 7\% more arrivals than the others, but also drops more often than the 128- and 256-object teachers, and the
arrivals per drop go from 37 to 41, 40 and 34. This is probably because the manipulation in our task shares a common
substructure across objects, so that a skill learned on one object also helps on another, which shows a potential for
scaling to more objects and suggests that one policy per object is not necessary.

\subsection{Exp.~5: Decoupled PPO}
We examine whether decoupled PPO helps the teacher balance the object and hand goals.
We compare it with two designs
that keep a single critic:
one trained on the summed reward, as in standard PPO, with the hand rewards scaled by 1, 2,
4 or 8 to raise their share,
and one trained on a normalized reward, whose two groups are each divided by the running
standard deviation of their own return and mixed with a hand weight $w$,
as decoupled PPO mixes its advantages. We run
the normalized single critic and decoupled PPO with $w$ of 0.15, 0.3 and 0.5.
Each teacher trains for 10k iterations
with three seeds. We evaluate them in the any-grasp-to-any-grasp task and report the object goal arrivals, the drops and the fingertip
error at arrival (Table~\ref{tab:ppo}).
An arrival needs the object within 0.1~rad and 1~cm of its goal and every fingertip within 3~cm (6~cm for the
thumb) of the hand goal.
More details are in Appendix~\ref{app:exp45}.

\begin{table}[t]
  \centering
  \caption{Decoupled PPO (Q5): teachers with a single critic, on the summed reward with the hand rewards scaled or on
  normalized reward groups, and with decoupled critics, evaluated in the any-grasp-to-any-grasp task. Arrivals and drops per 600 control steps (10~s), mean $\pm$ s.d. over three
  seeds.}
  \label{tab:ppo}
  \small
  \setlength{\tabcolsep}{4pt}
  \begin{tabular}{@{}lccc@{}}
    \toprule
    Setting & Arrivals $\uparrow$ & Drops $\downarrow$ & Fingertip (mm) $\downarrow$ \\
    \midrule
    \multicolumn{4}{@{}l}{\emph{Single critic, hand rewards scaled}} \\
    \quad $\times$1 & 2.02 $\pm$ 0.03 & 0.053 $\pm$ 0.004 & 17.7 $\pm$ 0.2 \\
    \quad $\times$2 & 2.57 $\pm$ 0.73 & 0.070 $\pm$ 0.001 & 16.0 $\pm$ 0.6 \\
    \quad $\times$4 & 2.91 $\pm$ 0.17 & 0.145 $\pm$ 0.015 & 14.8 $\pm$ 0.1 \\
    \quad $\times$8 & 2.45 $\pm$ 0.06 & 0.331 $\pm$ 0.010 & 14.1 $\pm$ 0.2 \\
    \midrule
    \multicolumn{4}{@{}l}{\emph{Single critic, reward groups normalized}} \\
    \quad $w = 0.15$ & 1.99 $\pm$ 0.03 & 0.056 $\pm$ 0.004 & 17.7 $\pm$ 0.5 \\
    \quad $w = 0.3$ & 3.14 $\pm$ 0.20 & 0.137 $\pm$ 0.015 & 15.6 $\pm$ 0.1 \\
    \quad $w = 0.5$ & 2.85 $\pm$ 0.25 & 0.439 $\pm$ 0.061 & 14.3 $\pm$ 0.4 \\
    \midrule
    \multicolumn{4}{@{}l}{\emph{Decoupled critics (ours)}} \\
    \quad $w = 0.15$ & 1.88 $\pm$ 0.19 & 0.051 $\pm$ 0.003 & 17.5 $\pm$ 0.5 \\
    \quad $w = 0.3$ & 3.05 $\pm$ 0.22 & 0.119 $\pm$ 0.005 & 14.8 $\pm$ 0.1 \\
    \quad $w = 0.5$ & 1.71 $\pm$ 0.10 & 0.396 $\pm$ 0.037 & 15.1 $\pm$ 0.2 \\
    \bottomrule
  \end{tabular}
\end{table}

Table~\ref{tab:ppo} shows the results.
All three designs show the same trade-off: a larger hand weight generally brings the fingertips closer to their goal
but drops the object more often, and the arrivals peak at a
middle weight.
Decoupled PPO with $w = 0.3$ shows the best balance between object tracking, hand tracking and avoiding drops.
The standard single critic with its hand rewards scaled by 4 gives comparable arrivals and hand tracking, but drops
22\% more often.
The single critic with normalized reward groups
also reaches decoupled PPO's arrivals at $w = 0.3$ (3.14), but drops 15\% more often, with the fingertips
0.8~mm farther from the goal.
The results show that, in our decoupled PPO, both normalizing the reward groups and the separate critics help
train a teacher that tracks both the object and the hand.

\section{Conclusion}
\label{sec:conclusion}
We presented \methodname, a plug-and-play shared-autonomy system that enables in-hand manipulation in dexterous
teleoperation. An Intent Decoder reads the teleoperator's hand motion as a command from a motion vocabulary, and a
General Controller, trained in simulation with reinforcement learning on hundreds of procedurally generated objects and
distilled into a point cloud-based student, carries out the command on the robot hand while following the teleoperator's
hand. In 13 real-world teleoperation tasks that involve in-hand manipulation, \methodname succeeds in 88 of 130 trials,
while plain kinematic teleoperation completes only 6 of 130, showing that the system significantly increases dexterity
in teleoperation.

\textbf{Limitations and future work.} (1) Student distillation is the main bottleneck of the pipeline. Without key
observations such as the precise object pose or contact information, the student falls well behind the teacher. 
We believe that tactile sensing will bring important observation channels to the student,
and that with proper sim-to-real engineering, a student policy with tactile feedback can approach the teacher's performance.
(2) Our motion vocabulary does not cover every type of
in-hand manipulation, especially the use of articulated objects such as pliers. With a richer vocabulary, the intent
will also depend on context, such as the object in the hand, which our Intent Decoder does not use for now.
Together, these extensions can make the shared autonomy more comprehensive.

\bibliographystyle{plainnat}
\bibliography{references}

\twocolumn[{%
  \centering
  {\Huge Appendix\par}
  \vspace{1.5em}%
}]
\appendices
\section{Qualitative Results of the Real-World Experiments}
\label{app:real}
\begin{figure*}[p]
  \centering
  \setlength{\tabcolsep}{2pt}
  \begin{tabular}{@{}ccc@{}}
    \textbf{Apple} & \textbf{Hammer} & \textbf{Screwdriver} \\
    pick, turn 360$^\circ$, place & pick, repose, use, place & pick, fasten screw, place \\[2pt]
    \includegraphics[width=0.32\textwidth]{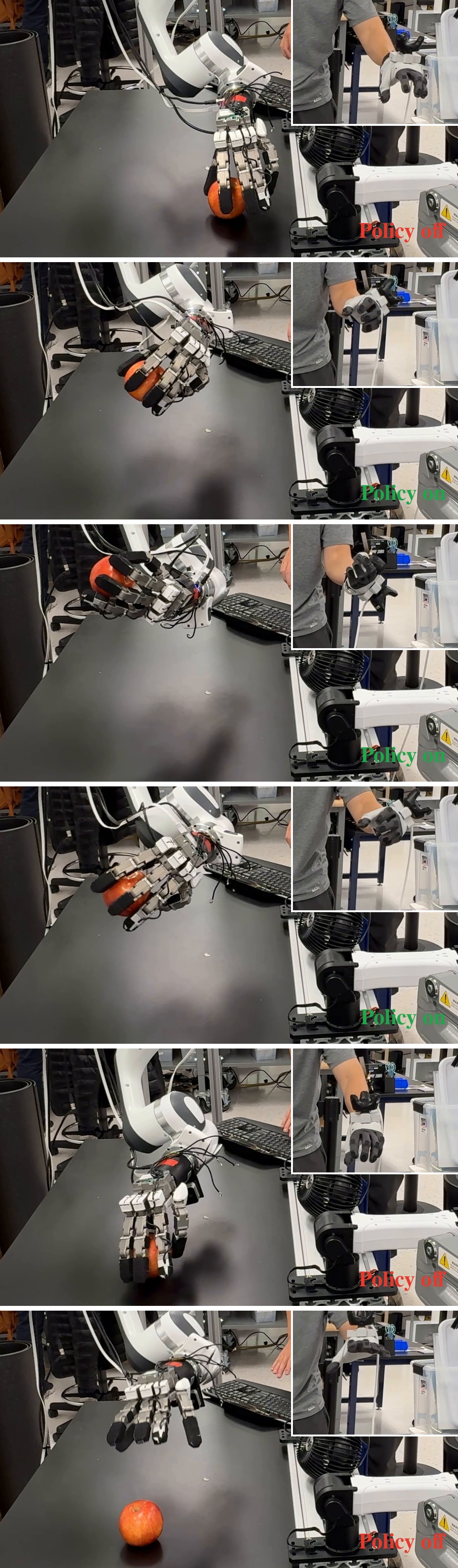} &
    \includegraphics[width=0.32\textwidth]{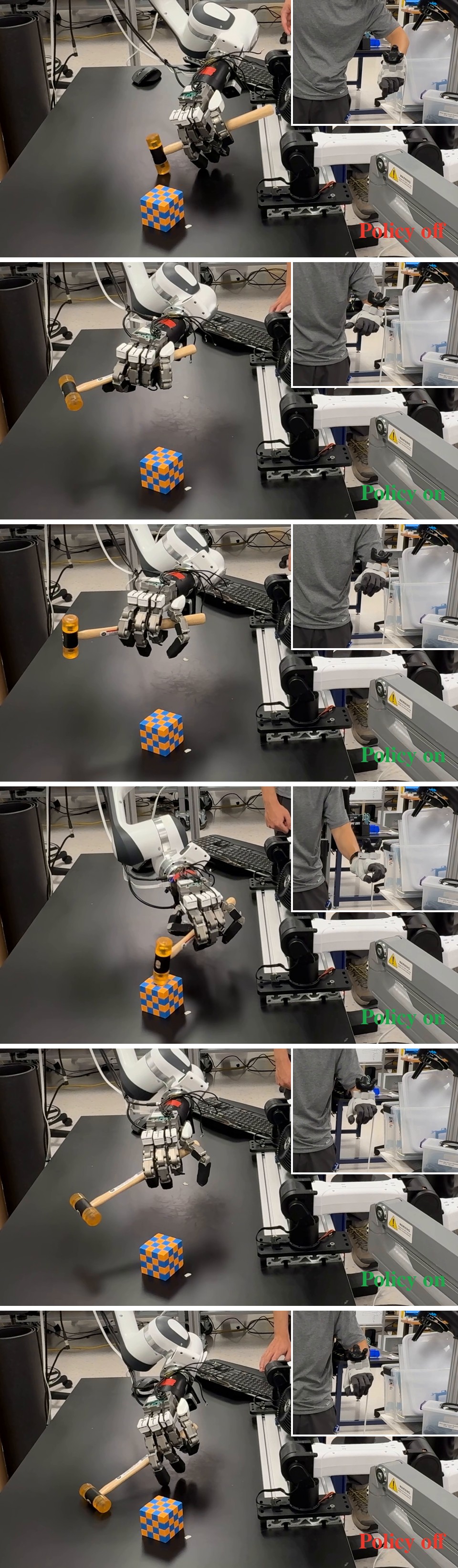} &
    \includegraphics[width=0.32\textwidth]{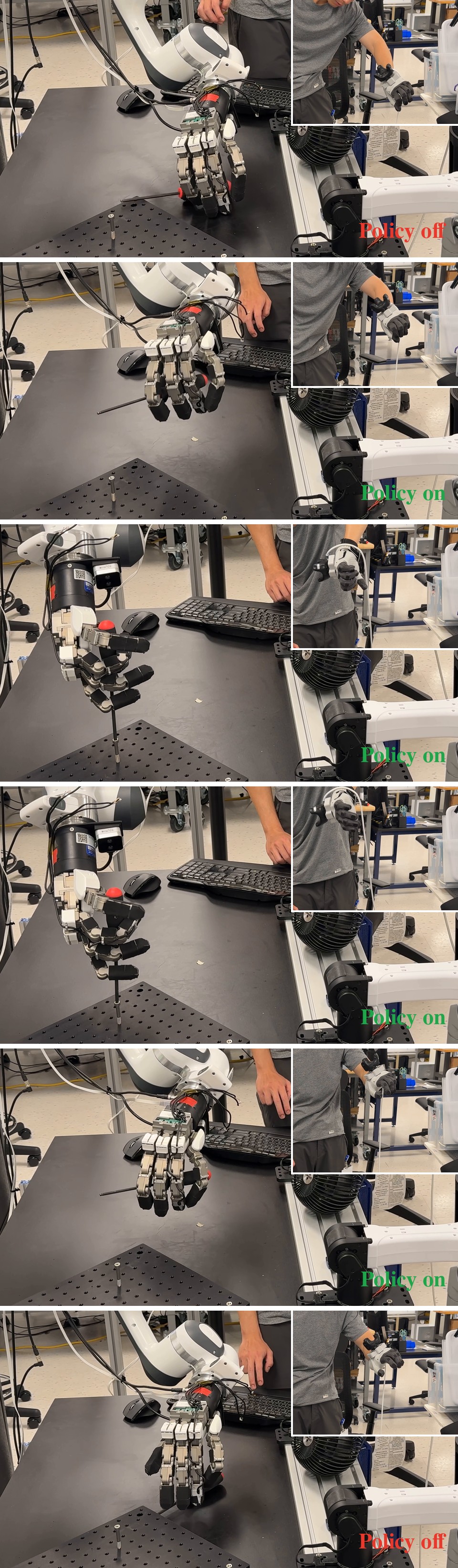}
  \end{tabular}
  \caption{Real-world rollouts with the hand on the arm: one rollout per task in Table~\ref{tab:real}, six frames from
  top to bottom. The inset at the upper right of each frame shows the teleoperator's hand. Policy on: \methodname
  controls the robot hand. Policy off: plain kinematic teleoperation.}
  \label{fig:app_real_arm}
\end{figure*}

Figs.~\ref{fig:app_real_upright} and~\ref{fig:app_real_down} show one rollout of each fixed-hand task in
Table~\ref{tab:real}, and Fig.~\ref{fig:app_real_arm} one rollout of each task with the hand on the arm.

\newcommand{\approw}[3]{\textbf{#1} \newline #2 & \includegraphics[width=\linewidth]{figs/exp1_app/#3.jpg} \\[3pt]}

\begin{figure*}[p]
  \centering
  \setlength{\tabcolsep}{0pt}
  \begin{tabular}{@{}>{\raggedright\arraybackslash}m{0.14\textwidth}m{0.86\textwidth}@{}}
    \approw{Cube}{flip 180$^\circ$}{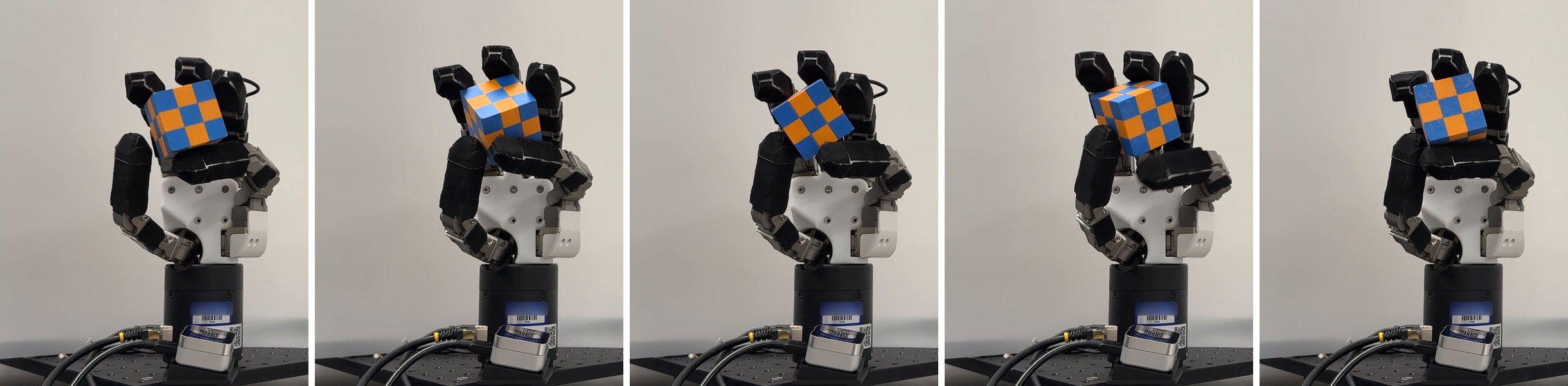}
    \approw{Toothpick tube}{logo to front, upright}{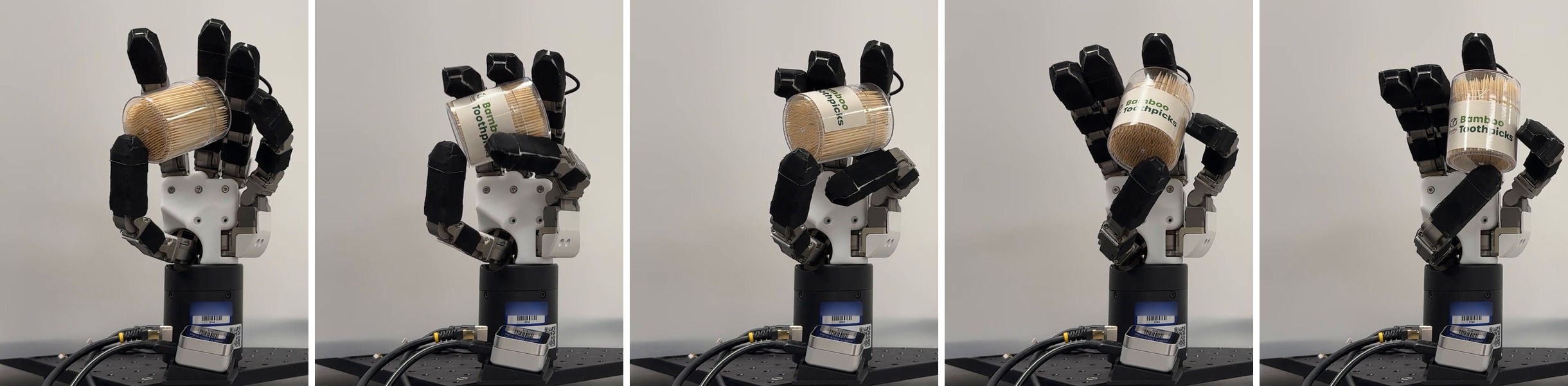}
    \approw{String coil}{logo to front, upright}{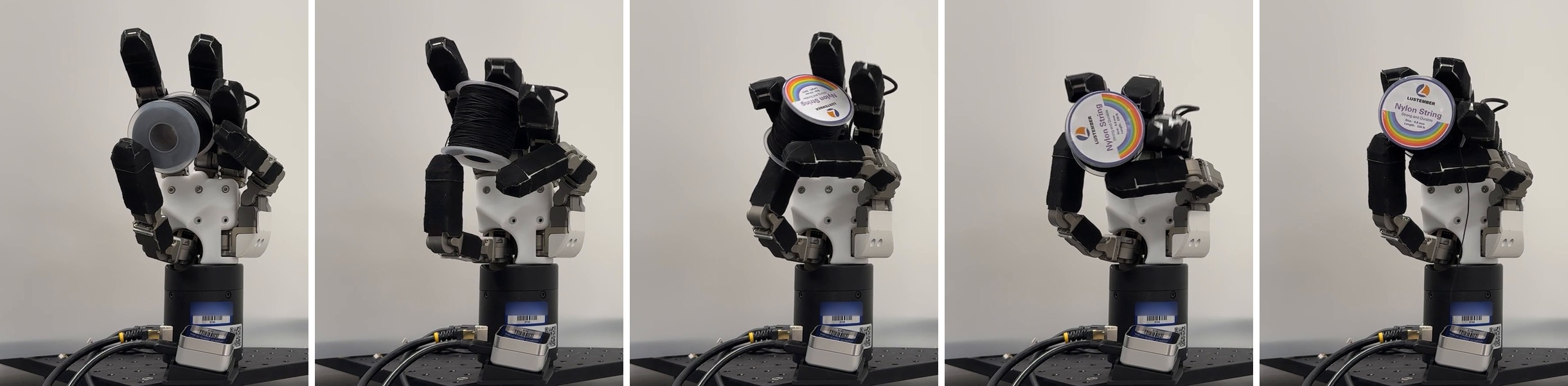}
    \approw{Screwdriver}{logo to front, horizontal}{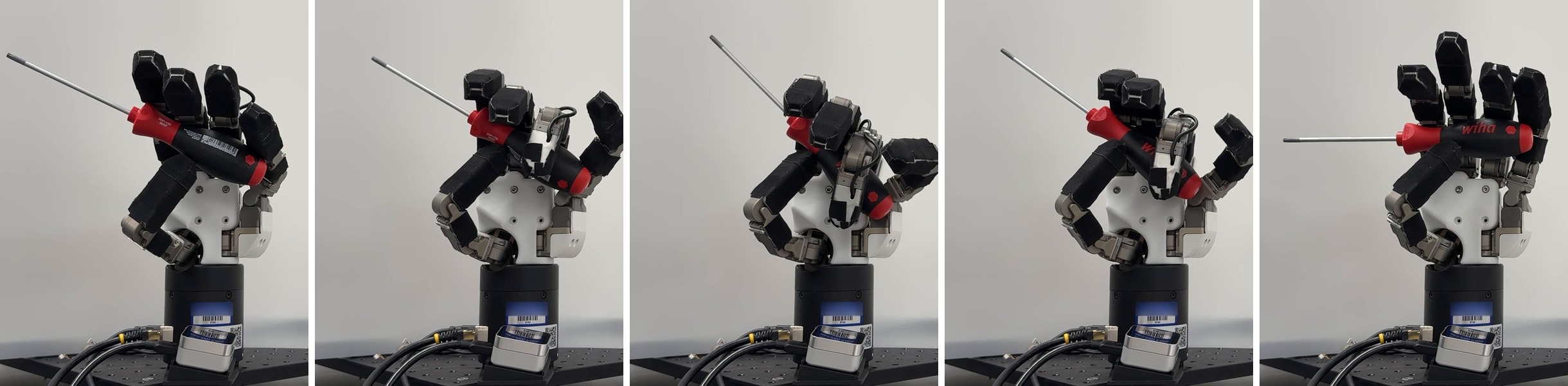}
    \approw{Marker}{logo to front, horizontal}{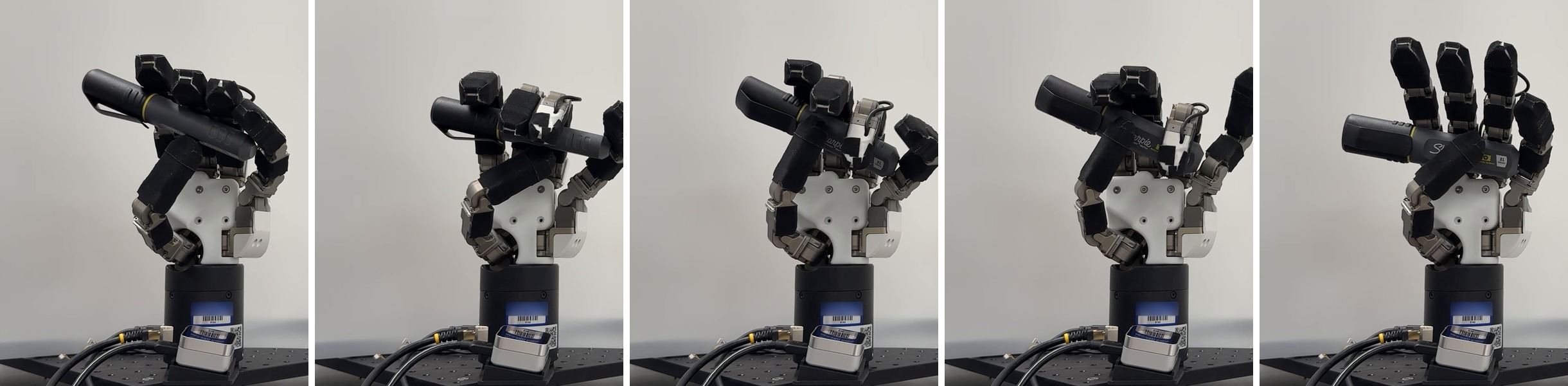}
  \end{tabular}
  \caption{Real-world rollouts with the fixed hand upright: one rollout per task in Table~\ref{tab:real}, five frames
  from left to right.}
  \label{fig:app_real_upright}
\end{figure*}

\begin{figure*}[p]
  \centering
  \setlength{\tabcolsep}{0pt}
  \begin{tabular}{@{}>{\raggedright\arraybackslash}m{0.14\textwidth}m{0.86\textwidth}@{}}
    \approw{Sphere}{flip 180$^\circ$}{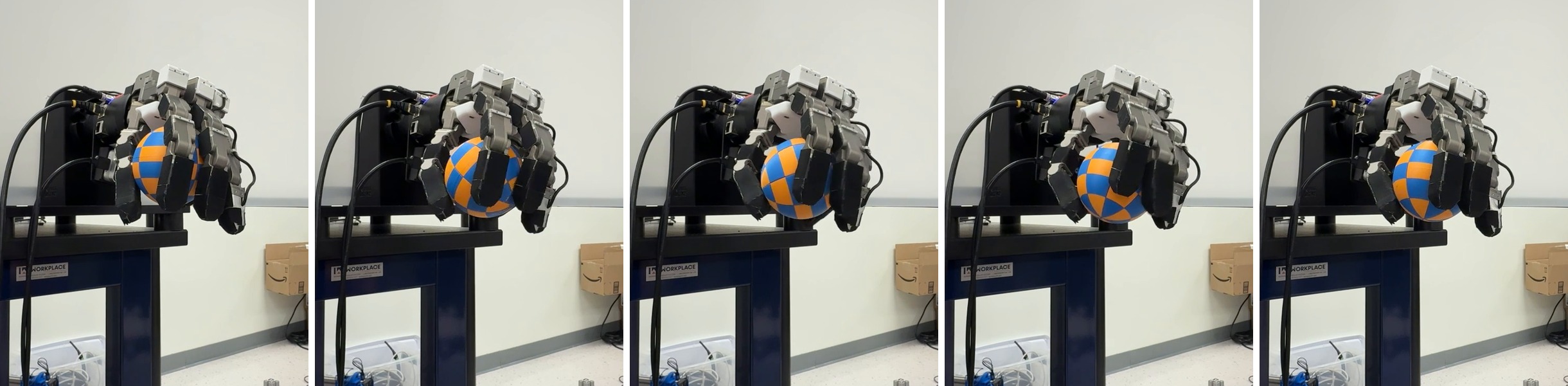}
    \approw{Toothpick tube}{logo down}{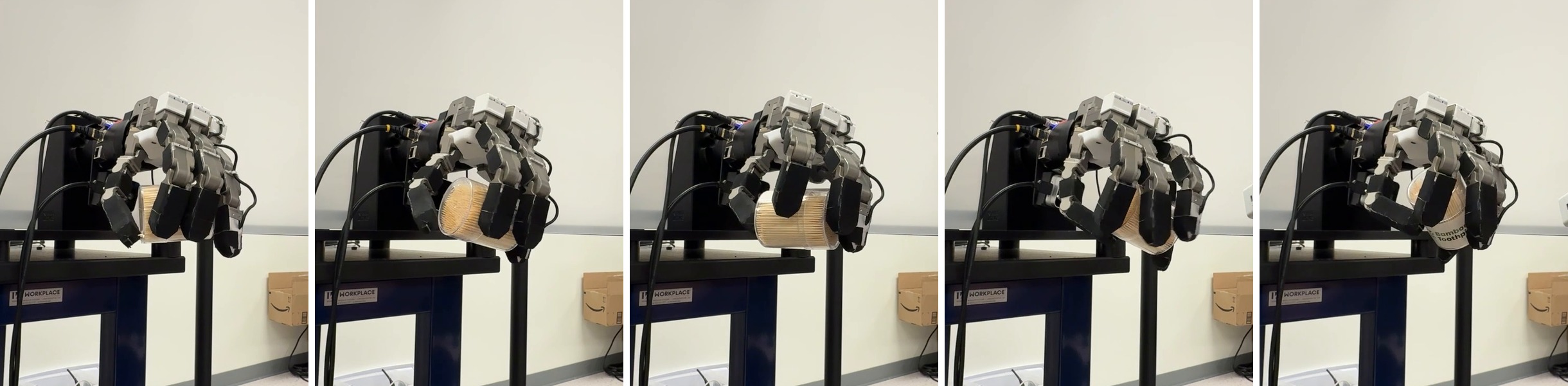}
    \approw{String coil}{reel in string against a pull}{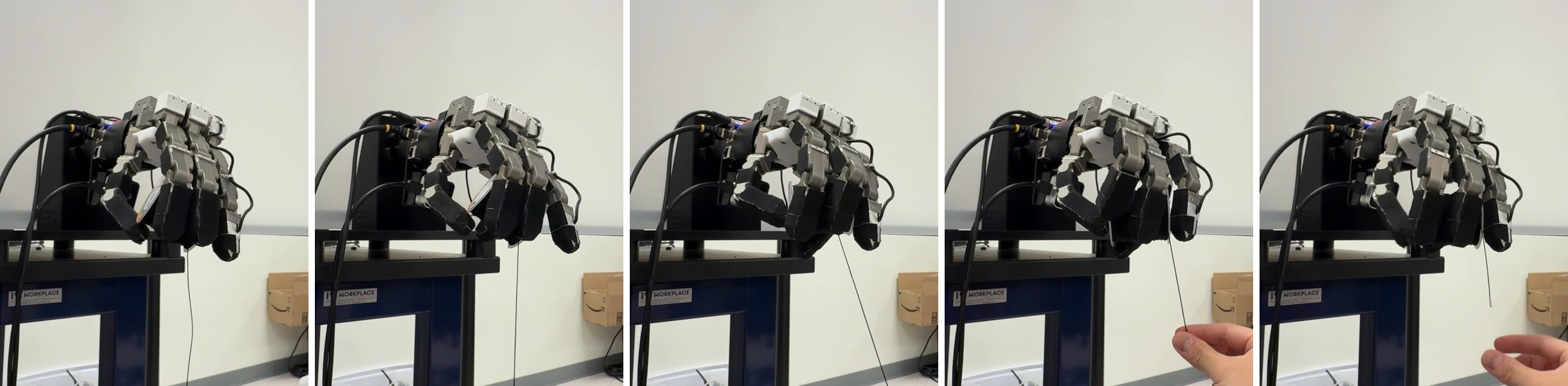}
    \approw{Hammer}{turn 180$^\circ$, slide to end}{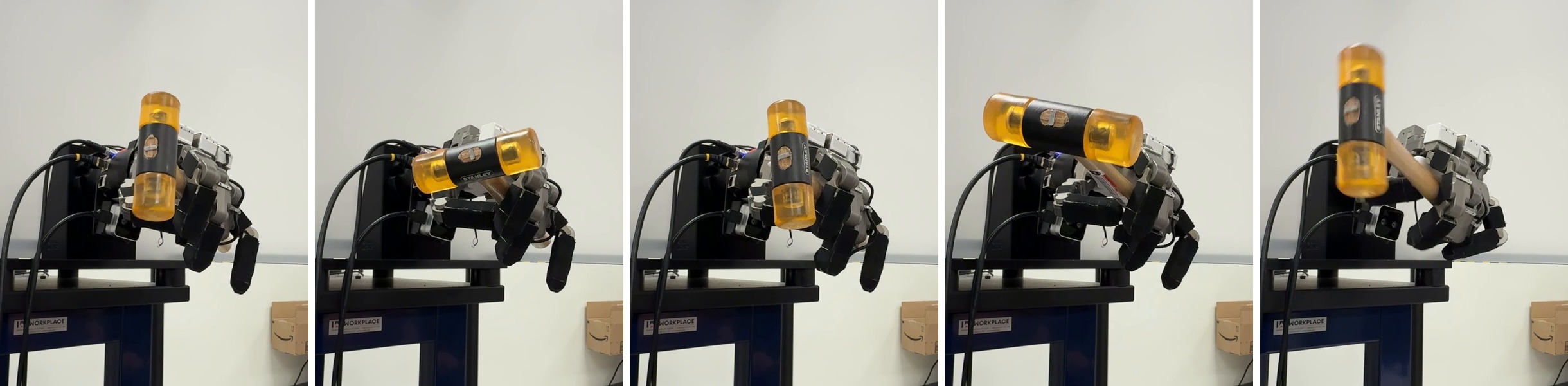}
    \approw{Socket wrench}{socket head down}{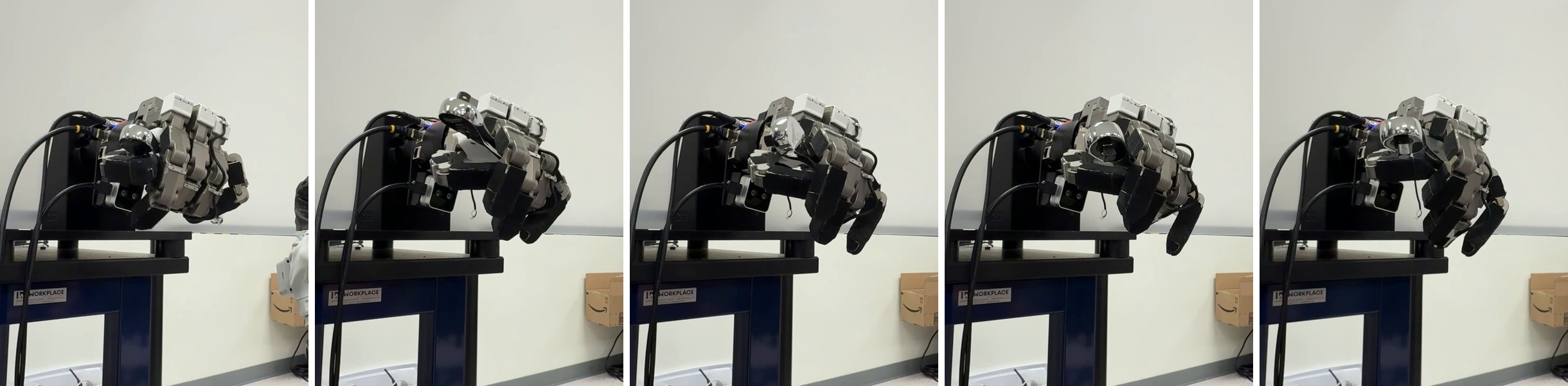}
  \end{tabular}
  \caption{Real-world rollouts with the fixed hand palm down: one rollout per task in Table~\ref{tab:real}, five frames
  from left to right.}
  \label{fig:app_real_down}
\end{figure*}

\section{Additional Implementation Details}
\label{app:impl}

\subsection{Motion Vocabulary and Coordinate System}
\label{app:vocab}
\textbf{Coordinate system.} All commands are expressed in the unified frame $(N, A, B)$ of
Fig.~\ref{fig:vocab_axes}. $N$ is the palm normal, pointing out of the palm, and $B = A \times N$. For a compact
object, $A$ and $B$ are fixed in the palm: $A$ points toward the thumb and $B$ toward the fingertips. For a rod, $A$
is the rod's axis projected onto the palm plane and signed toward the thumb side, since we assume that common rod
manipulation mainly moves the rod within the palm plane. $B$ is then perpendicular to the rod in the palm plane.
Because the DG-5F is a left hand, $(N, A, B)$ is a left-handed triple in this order. The sign of each rotation
follows the right-hand rule about its own axis. Following the same assumption, every rod start and goal in training
keeps the rod's axis in the palm plane: spins, slides and lateral moves never tilt it, and pivots turn it about $N$.
If a held rod has tilted out of the palm plane, its next command starts from its pose projected onto the plane, so
that the goal also brings the rod back into it.

\textbf{Vocabulary on each object type.} Table~\ref{tab:app_vocab} lists the motion types on each object type.
Compact objects use all 10 types. Rods use 6 of them: a rod is not rotated about $B$, pushed or pulled, and these
commands become a hold on a rod. On a rod, a rotation about $A$ is a \emph{spin}, a rotation about $N$ a
\emph{pivot}, and a translation moves the rod along its axis (a \emph{slide}) or across it in the palm plane (a
\emph{lateral move}), whichever is nearest to the decoded direction $\psi$. A compact object's translation keeps the
decoded $\psi$.

\begin{table}[h]
  \centering
  \caption{The motion vocabulary on each object type. C: continuous. O: one-time.}
  \label{tab:app_vocab}
  \small
  \begin{tabular}{@{}lll@{}}
    \toprule
    Type & Compact object & Rod \\
    \midrule
    Hold & hold & hold \\
    Rotation $\pm N$ & rotation (C) & pivot (O) \\
    Rotation $\pm A$ & rotation (C) & spin (C) \\
    Rotation $\pm B$ & rotation (C) & -- (hold) \\
    Translation $\psi$ & translation (O) & slide (C), lateral (O) \\
    Push, pull & along $\pm N$ (O) & -- (hold) \\
    \bottomrule
  \end{tabular}
\end{table}

\textbf{Motions and limits.} Each command is a constant-speed motion from the object's pose when it starts: a
rotation about an axis through a center, a translation, or a hold. Compact rotations and spins turn about the
object's center and first lift it off the palm far enough to turn freely, and a pivot turns the rod about $N$
through the point where its axis crosses the palm's center line. Every motion stops at a limit
of the hand: a compact object's center stays within a 6.5~cm by 9~cm area of the palm plane and at most 5~cm off the
palm, and a rod stays held by its handle, within 45$^\circ$ of the thumb direction, and with its axis crossing the palm's
center line within a 10~cm range. Continuous motions go on until
the teleoperator stops them or they reach a limit, while one-time motions move the object by a bounded amount.

\textbf{Speeds.} Decoded speeds are clamped to the ranges of the recordings: 0.5--1.4~rad/s for rotations,
1.9--3.75~cm/s for translations, and 1.9--2.8~cm/s for pushes and pulls. The student observes $\bar{\mathbf{c}}_t$
after normalization: its angular rates divided by 1.4~rad/s, $v_N$ by 2.8~cm/s, and $v_A$ and $v_B$ by 3.75~cm/s.

\textbf{The teacher's goals.} Apart from the recorded goals (Sec.~\ref{sec:integration}), 15\% of the goals are
finger gestures, in which the object holds still while one or two fingers move to a pose clear of it. For the other
goals, the motion type is drawn with probabilities 0.5 for a rotation, 0.25 for a
translation, 0.1 for a push or a pull and 0.15 for a hold on a compact object, and 0.25 for a spin, 0.25 for a slide,
0.2 for a pivot, 0.15 for a lateral move and 0.15 for a hold on a rod. Rotations and spins turn 0.54--1.5~rad, half
of them the full 1.5~rad. Pivots turn from 0.54~rad up to the 45$^\circ$ limit. Translations, slides and lateral
moves cover 2--4~cm, and pushes and pulls cover 2--3~cm. Since each goal is paced over $H = 64$ control steps
(1.07~s), these amounts span the same speed ranges as the decoded commands. A compact rotation's axis is tilted
uniformly within 12$^\circ$ of its type's axis, so that the teacher also learns nearby axes. In 15\% of the one-time
goals, the requested amount runs past a limit of the hand, so that the goal stops there, as a teleoperator's command
would.

\subsection{Intent Decoder}
\label{app:decoder}
\textbf{Network.} The decoder's window $\mathbf{h}_{t - T_{\mathrm{hist}} : t}$ spans $T_{\mathrm{hist}} = 1.6$~s,
96 frames at 60~Hz of the glove's 20 finger joint angles and their velocities, standardized with their statistics over the recordings. Four 1-D convolutions with a kernel size of 5,
with 64, 64, 96 and 96 channels and GELU activations, all but the first with a stride of 2, are followed by a hidden layer
of 128 units, with a dropout of 0.2 before each linear layer. The network predicts at 8 points spread evenly over the
last 64 frames of the window, the last at the newest frame. At each point, it outputs the 10 motion-type logits, the
standardized log speed of each of the three motion families, and the direction $(\cos\psi, \sin\psi)$. The newest
point gives the command, and the older ones serve as auxiliary targets. The network has 273k parameters.

\textbf{Labels and augmentation.} We re-time each motion's label to its onset in the teleoperator's own finger
speed, plus a 0.2~s delay, so that a label never leads the hand. The labels of continuous motions, of direct
switches between two motions, and of motions without a clear onset keep a constant lag of 0.15--0.4~s behind the
recorder instead. We augment the windows with time warping (0.6--1.6$\times$ playback, with the target speeds
scaled alike), and with a per-joint bias, constant over each window, and per-frame noise, with standard deviations
of 2$^\circ$ and 0.3$^\circ$, for calibration drift and sensor noise. 2\% of the frames are lost and replaced by
the previous one. In 25\% of the windows after a stroke's start, another stroke is spliced in 0--1~s before it, and
in 25\% of the windows of a continuous motion, another continuous motion is put directly before it.

\textbf{Training.} At each point, the loss sums the cross-entropy of the motion type, 0.5 times the squared error of
the true family's log speed on motions, and 0.5 times $1 - \cos$ of the direction error on translations. The newest
point has a weight of 1 and the others 0.5. Batches of 256 windows draw holds three times as often as each motion type.
We train with AdamW and a weight decay of 0.01 for 10k steps, with a one-cycle learning rate that peaks at
$2 \times 10^{-3}$. We split the takes into
five folds, balanced over object type, motion type and recording mode, and train one model without each fold for the
evaluation below. The deployed decoder is trained on all takes.

\textbf{Latching rule.} Every two control steps (30~Hz), the latching rule reads the newest point of the latest
prediction: its most probable motion type other than a hold, the speed of that type's family, clamped to the ranges
of Appendix~\ref{app:vocab}, the direction $\psi$ for a translation, and the probability of a hold,
$P(\mathrm{hold})$. A motion starts when four predictions in a row (0.13~s) name the same type with
$P(\mathrm{hold}) < 0.4$, and stops as soon as one prediction has $P(\mathrm{hold}) > 0.5$. In the first $H/2$
steps after a start, two predictions in a row that name another type switch the motion to it, once per start. At
step $H/2$ of a motion's chunk, the command is refreshed if the prediction names another type, a speed more than
20\% off, or a translation direction turned by more than 20$^\circ$. At step $H$, a motion's chunk is refreshed
with the latest prediction, and a hold's chunk with another hold.

\textbf{Offline evaluation.} Table~\ref{tab:app_decoder} evaluates the decoder through the latching rule on the 262
held-out recordings of Exp.~3, which contain 288 single strokes and moves between holds, 29 continuous motions, and
7.7~min of holds. Each decode comes from the model that did not see its recording, and all times are measured against
the teleoperator's own hand.

\begin{table}[h]
  \centering
  \caption{The Intent Decoder on the 262 held-out recordings, through the latching rule. A motion is fully right when
  the right type is latched throughout, starting and stopping within 0.5~s of the hand, with no other type in between
  and a translation within 30$^\circ$ of the motion's direction. Progress and wrong motion are the latched commands' motion along
  and off the commanded direction, as shares of the commanded amount.}
  \label{tab:app_decoder}
  \small
  \begin{tabular}{@{}lr@{}}
    \toprule
    Metric & Value \\
    \midrule
    Motions fully right & 70.1\% \\
    First latched type right & 83.3\% \\
    Progress, median & 0.96 \\
    Wrong motion, mean & 0.16 \\
    Start delay, median & 0.28~s \\
    Stop delay, median & 0.30~s \\
    Translation direction error, median & 9.4$^\circ$ \\
    Continuous motions: time on the right type & 94.7\% \\
    Continuous motions: speed gain, median & 0.93 \\
    False starts during holds & 1.95 per min \\
    False starts during finger movements & 7.5 per min \\
    \bottomrule
  \end{tabular}
\end{table}

\subsection{Teacher Policy}
\label{app:teacher}
\begin{figure}[t]
  \centering
  \includegraphics[width=0.4\columnwidth]{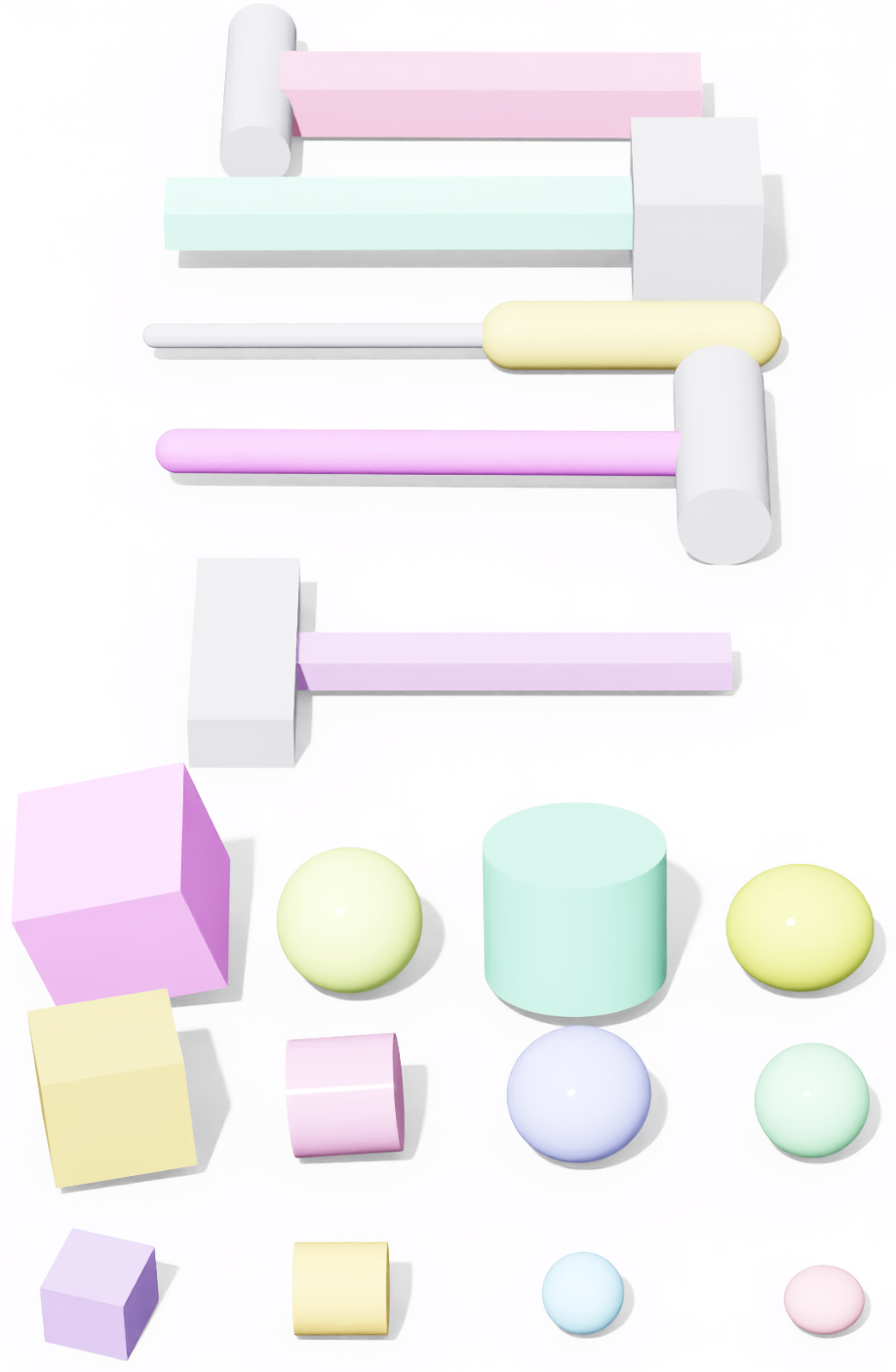}
  \caption{Examples of the procedurally generated training objects: rods with different handles and heads (top),
  and compact objects of different shapes and sizes (bottom).}
  \label{fig:objects}
\end{figure}

\textbf{Objects.} Half of the 256 training objects are compact objects: boxes, spheres, cylinders and ellipsoids,
3--8~cm across. The other half are rods: capsule- or box-shaped handles, 11--30~cm long, either bare or with a
hammer, mallet, screwdriver or block head. Together, they form 14 object families. Fig.~\ref{fig:objects} shows
examples.

\textbf{Episodes.} The teacher trains in 10{,}240 parallel environments, 40 for each of the 256 objects, with the
policy at 60~Hz and the simulation at 120~Hz. Each 10~s episode (600 control steps) starts from a random grasp of the
bank, with the hand and the object turned together to a random orientation, so that gravity points in every direction
of the hand frame equally often. The object settles for 10 control steps before the first goal is drawn.

\textbf{Goals, arrival and termination.} Each goal $\mathbf{g} = (\mathbf{g}^{\mathrm{obj}}, \mathbf{g}^{\mathrm{hand}})$ comes with a
\emph{reference}: a path that moves the object from its pose when the goal starts to $\mathbf{g}^{\mathrm{obj}}$ at a constant
speed over $H = 64$ control steps. The tracking rewards and the gate of the hand rewards follow the reference's current
waypoint, while the arrival is judged against the goal itself. A goal counts as reached once its $H$ steps have passed
and the object is within 0.1~rad and 1~cm of $\mathbf{g}^{\mathrm{obj}}$, with every fingertip
within 3~cm (6~cm for the thumb) of its position in the hand goal. On a recorded goal (Sec.~\ref{sec:integration}),
these fingertip limits are doubled, since the recorded hand pose is less physically plausible.
On a finger gesture (Appendix~\ref{app:vocab}), only the moved fingertips must be
within 3~cm of their goal. An arrival within $H + 5$ steps is on time. From step 130, a goal whose object has reached
$\mathbf{g}^{\mathrm{obj}}$ but whose hand has not moves on without an arrival. Each new goal is drawn from the object's pose at the
end of the previous one. An episode ends after 10~s, or when the object is more than 0.5~m from the hand, which we
count as a drop.

\textbf{Observations.} The actor and the two critics read the same privileged observations
(Table~\ref{tab:app_teacher_obs}), normalized by running statistics. From iteration 20k, the actor reads them late, by
delays drawn per episode: the joints and the contacts 0--2 control steps late, and the object, goal and geometry groups,
independently, 0--2 steps late. The hand also applies each joint target 1--3 physics steps (8.3~ms each) late. The
critics read the current values.

\begin{table}[h]
  \centering
  \caption{The teacher's observations, in the hand frame.}
  \label{tab:app_teacher_obs}
  \small
  \begin{tabular}{@{}>{\raggedright\arraybackslash}p{0.2\columnwidth}>{\raggedright\arraybackslash}p{0.62\columnwidth}r@{}}
    \toprule
    Group & Contents & Dim. \\
    \midrule
    Proprio\-ception & joint positions, joint velocities, the last action, and the
    smoothed joint targets & 80 \\
    Gravity & the gravity direction & 3 \\
    Object & position, orientation, linear and angular velocity, and a shape descriptor: rod or compact, the kind
    (one-hot), the extents of the body and of the head, the head's offset, the nominal mass and center of mass, and
    the grip interval along a rod & 39 \\
    Contacts & contact force with the object on the five fingertip pads, the palm and the 20 finger links, clipped at
    20~N & 78 \\
    Geometry & for 11 points on the fingertips, distal links and palm: the signed distance to the object's surface
    (clipped at 10~cm), the surface normal, and the nearest surface point in the object's frame & 77 \\
    Goal & the object goal pose, the hand goal, the reference's current waypoint, the phase $\min(\tau / H, 1)$, and
    the rotations still to go to the goal and to the waypoint & 41 \\
    \bottomrule
  \end{tabular}
\end{table}

\textbf{Rewards.} Table~\ref{tab:app_teacher_rew} lists the reward terms of the two groups. $d$ and $\theta$ are the
object's position and rotation errors to the reference's waypoint. The progress terms pay, per meter or radian, how far
the object's distance to $\mathbf{g}^{\mathrm{obj}}$ falls below the lowest it has reached during the goal, a lowest value that
relaxes by 0.5~cm/s and 0.05~rad/s so that recovering from a slip pays again. Each payout is capped at 0.15~m/s and
3~rad/s, faster than any goal, so that a falling object earns nothing. Every hand term is multiplied by the ramp
$\rho = \mathrm{clip}\big((\tau / H - 0.5) / 0.5, 0, 1\big)^2$, which is zero in the first half of the goal, and the
positive terms also by the gate $\gamma = e^{-(\theta / 0.15)^2} e^{-(d / 1.5\,\mathrm{cm})^2}$, which pays for the
hand only while the object follows the reference.

\begin{table}[h]
  \centering
  \caption{The teacher's reward terms. $\mathbf{a}_t$: action. $\mathbf{q}_t$: joint positions. $\bar{d}_{\mathrm{tip}}$,
  $\bar{\theta}_{\mathrm{tip}}$: the fingertips' mean position and orientation errors to the hand goal.}
  \label{tab:app_teacher_rew}
  \small
  \begin{tabular}{@{}lr>{\raggedright\arraybackslash}p{0.37\columnwidth}@{}}
    \toprule
    Term & Weight & Form \\
    \midrule
    \multicolumn{3}{@{}l}{\emph{Object group}} \\
    Tracking, position & 1, 2 & $e^{-(d / \sigma)^2}$, $\sigma$ = 6, 1.4~cm \\
    Tracking, rotation & 1, 2 & $e^{-(\theta / \sigma)^2}$, $\sigma$ = 1.2, 0.4~rad \\
    Progress, position & 100 & per meter closed \\
    Progress, rotation & 6 & per radian closed \\
    Arrival & 50 & per arrival \\
    On time & 25 & per arrival within $H + 5$ steps \\
    Object acceleration & $-0.6$, $-0.6$ & $1 - e^{-(a / \sigma)^2}$, $\sigma$ = 15~m/s$^2$, 630~rad/s$^2$ \\
    Action rate & $-0.1$ & $\|\mathbf{a}_t - \mathbf{a}_{t-1}\|^2$ \\
    Action & $-5 \times 10^{-4}$ & $\|\mathbf{a}_t\|^2$ \\
    Joint velocity & $-1.5 \times 10^{-4}$ & $\|\dot{\mathbf{q}}_t\|^2$ \\
    Torque & $-1$ & N~m above the rated 0.4~N~m, summed over the joints \\
    \midrule
    \multicolumn{3}{@{}l}{\emph{Hand group}, $\times\,\rho$} \\
    Joint distance & $-0.5$ & $\|\mathbf{q}_t - \mathbf{g}^{\mathrm{hand}}\|$ \\
    Joint kernel & 1 & $\gamma\, e^{-(\|\mathbf{q}_t - \mathbf{g}^{\mathrm{hand}}\| / 1.3)^2}$ \\
    Fingertip position & 0.5 & $\gamma\, e^{-(\bar{d}_{\mathrm{tip}} / 1.8\,\mathrm{cm})^2}$ \\
    Fingertip orientation & 0.5 & $\gamma\, e^{-(\bar{\theta}_{\mathrm{tip}} / 0.37)^2}$ \\
    \bottomrule
  \end{tabular}
\end{table}

\textbf{Actions and network.} The actor outputs the mean of a Gaussian over the 20 joint targets in $[-1, 1]$, with a
learned noise standard deviation per joint that starts at 1. Each target is mapped onto its joint's limits and smoothed
by an exponential moving average with $\alpha = 0.1$, and the hand's PD controller tracks it with the joint torque
capped at the hand's 2~N~m peak. The actor has a GRU with 256 units followed by an MLP of 1024, 1024, 512 and 512
units with ELU activations, which reads the GRU's output beside the observation. The two critics share a second
GRU of the same size, each with its own MLP of the same sizes. The actor has 2.9M parameters and the two critics
5.3M in total.

\textbf{Optimization.} We train with decoupled PPO (Eq.~\ref{eq:mix}, $w = 0.3$) on 16 steps per environment per
iteration, with 4 epochs of 4 minibatches, an adaptive learning rate from $3 \times 10^{-4}$ with a KL target of
0.016, $\gamma = 0.99$, $\lambda = 0.95$, a clip ratio of 0.1, an entropy coefficient of 0.002, a value-loss
coefficient of 4 and a gradient-norm limit of 1. A penalty of 0.1 times the squared excess of each action mean beyond
$\pm 1$ keeps the means within the action range. From iteration 38k, the ceiling of the noise standard deviation falls
from 0.3 to 0.1 over 1k iterations, and training ends at 40k iterations.

\textbf{Randomization.} Each joint's PD stiffness and damping are drawn per environment, log-uniformly from
5--8.5~N~m/rad and 0.23--0.37~N~m~s/rad, around the gains we measured on the real hand. The contact friction, shared by
the hand and the object, is also drawn from 0.3--1.0, and the object's mass, log-uniformly from 25--300~g for compact objects and
50--500~g for rods.

\textbf{Curricula.} Table~\ref{tab:app_teacher_curr} lists how the task and the rewards change over training.

\begin{table}[h]
  \centering
  \caption{The teacher's curricula, in training iterations.}
  \label{tab:app_teacher_curr}
  \small
  \begin{tabular}{@{}ll>{\raggedright\arraybackslash}p{0.42\columnwidth}@{}}
    \toprule
    Curriculum & Iterations & Change \\
    \midrule
    Goal size & 0--6.25k & ranges grow from their lower ends to full \\
    Hand tilt & 0--3k & from upright to any orientation \\
    Object assist & 0.1k--4k & weight compensation from 1 to 0 \\
    Acceleration penalties & 0--1k & weights from 0 to full \\
    Progress rewards & 1k--2k & weights from 0 to full \\
    Torque penalty & 0--7k & weight from 0 to full \\
    Recorded goals & 3k--9k & share from 0 to 40\% \\
    Friction & 3k--9k & lower end from 0.7 to 0.3 \\
    Delays & from 20k & switched on \\
    Noise ceiling & 38k--39k & from 0.3 to 0.1 \\
    \bottomrule
  \end{tabular}
\end{table}

\subsection{Student Policy}
\label{app:student}
\textbf{Training environment.} The student trains in 1{,}024 parallel environments that render the wrist camera, in
the teacher's task at the end of its curricula (Table~\ref{tab:app_teacher_curr}): full-size goals, any hand
orientation, no weight compensation, the delays on, and 40\% recorded goals. The frozen teacher reads its own
observations with its delays, except that its object goal is the sliding goal described below.

\textbf{Command streams.} In each environment, the synthetic teleoperator gives a sequence of holds and motions. A
hold lasts 0.5--3~s. A motion has one type, speed and direction, and lasts from 0.3 to 6~s. 25\% of the motions are
followed directly by another motion of another type (40\%), at another speed (30\%) or in the reverse direction
(30\%). Motion types are drawn per object type (Appendix~\ref{app:vocab}), and speeds within the ranges of the decoded
commands. The stream turns these commands into decodes at 30~Hz with the errors of the decoder, measured on its held-out
recordings: drifting speed and direction, wrong starts, false starts during holds, and brief dropouts and confusions
during motions. Through the latching rule of Sec.~\ref{sec:decoder}, its chunks then end at step $H$, at step $H/2$, at
another step or with a stop as often as the real decoder's do. In 25\% of the environments, the stream instead replays the decodes that an earlier version of the
Intent Decoder produced on held-out recordings.

\textbf{Sliding goal.} While the student is commanded by $(\bar{\mathbf{c}}_t, \mathbf{g}^{\mathrm{hand}})$, the frozen teacher is
given the goal $(\mathbf{g}^{\mathrm{obj}}_t, \mathbf{g}^{\mathrm{hand}})$, with the same hand goal and a sliding object goal
$\mathbf{g}^{\mathrm{obj}}_t$. Let $t_a$ be the step of the last refresh, $\tau = t - t_a$, $\Delta t = 1/60$~s, and
$(\mathbf{R}_{t_a}, \mathbf{p}_{t_a})$ the object's pose at $t_a$. At the refresh, the latched command
$\bar{\mathbf{c}}_t = (\boldsymbol{\omega}, \mathbf{v})$ is resolved on the object (Appendix~\ref{app:vocab}) into a
reference path of poses $\bar{\mathbf{P}}(k) = (\bar{\mathbf{R}}(k), \bar{\mathbf{p}}(k))$, $k \geq 0$ steps after
the refresh,
\begin{equation}
  \begin{split}
    \bar{\mathbf{R}}(k) &= e^{k \Delta t\, [\boldsymbol{\omega}]_\times}\, \mathbf{R}_{t_a}, \\
    \bar{\mathbf{p}}(k) &= \mathbf{o} + e^{k \Delta t\, [\boldsymbol{\omega}]_\times} (\mathbf{p}_{t_a} - \mathbf{o})
      + k \Delta t\, \mathbf{v},
  \end{split}
  \label{eq:app_path}
\end{equation}
where $[\cdot]_\times$ is the skew-symmetric matrix and $\mathbf{o}$ is the center of rotation: the object's center, or
for a pivot the point where the rod's axis crosses the palm's center line. Compact rotations and spins also lift the
object slightly off the palm first, and the path stops at the hand's limits (Appendix~\ref{app:vocab}). The teacher
observes the waypoint $\bar{\mathbf{P}}(\tau)$ and, as its object goal, the pose $\ell_t$ steps ahead of it,
\begin{equation}
  \mathbf{g}^{\mathrm{obj}}_t = \bar{\mathbf{P}}(\tau + \ell_t), \quad
  \ell_t = \mathrm{clip}\big(8 + \mathrm{round}(\kappa\, b_t),\, 0,\, 48\big),
  \label{eq:app_sliding}
\end{equation}
which continues past the end of the chunk. The gain $\kappa$ is 1 for rotations and 3 for translations, and $b_t$ is how many
steps the object lags behind the waypoint,
\begin{equation}
  b_t = \min(\tau, k_{\max}) - \frac{a_t}{s\, \Delta t},
\end{equation}
where $s$ is the commanded speed, $k_{\max}$ the number of steps to the limit, and $a_t$ the object's rotation about the
command's axis, or its displacement along it, since $t_a$. The goal thus slides along the commanded motion at the
commanded speed, a few steps ahead of the object, instead of jumping to a far goal, and it moves further ahead when the
object falls behind. For a hold, $\bar{\mathbf{c}}_t = \mathbf{0}$ and $\mathbf{g}^{\mathrm{obj}}_t$ is the object's pose at the
refresh. With the sliding goal, the teacher moves compact objects at 0.93--1.03 times the commanded speed on the
decoder's command streams, and rods at 0.78--0.82 times on translations.

\textbf{Observations.} Table~\ref{tab:app_student_obs} lists the student's observations, which the real hand also
provides. The student observes no joint velocities, which the real hand's driver does not report, and its history of
joint positions carries them instead. Its joint readings carry an encoder's errors: white noise of 1~mrad every step,
and a bias drawn uniformly within $\pm 0.04$~rad per episode and joint. The proprioception history and the point cloud
arrive with the teacher's delays, while the latching rule gives the command, its phase and the hand goal on time.

\begin{table}[h]
  \centering
  \caption{The student's observations.}
  \label{tab:app_student_obs}
  \small
  \begin{tabular}{@{}>{\raggedright\arraybackslash}p{0.2\columnwidth}>{\raggedright\arraybackslash}p{0.62\columnwidth}r@{}}
    \toprule
    Group & Contents & Dim. \\
    \midrule
    Proprio\-ception & 8 steps of the joint positions (normalized to their limits) and the last action & 320 \\
    Command & the latched command $\bar{\mathbf{c}}_t$, normalized as in Appendix~\ref{app:vocab} & 6 \\
    Phase & $\tau / H$ & 1 \\
    Gravity & the gravity direction in the hand frame & 3 \\
    Hand goal & $\mathbf{g}^{\mathrm{hand}}$, normalized to the joint limits & 20 \\
    Point cloud & 512 points, each with its position and its distance to the hand's surface & 2048 \\
    \bottomrule
  \end{tabular}
\end{table}

\textbf{Point cloud.} Isaac Lab renders the depth image of the D405, at its mount pose fitted to real point clouds of
the hand, at a quarter of the camera's resolution (212 $\times$ 120 pixels) every control step. A depth model fitted to
the real D405 on the hand then turns the true depth into the depth the camera returns. It adds offsets shared within each
surface (1--2.5~mm), blurs depth steps, and drops pixels in lasting clumps, most of them within 7~cm of the camera and
where one of the two imagers cannot see. It also adds a per-frame jitter of 0.2--0.7~mm that grows with the depth.
Surfaces nearer than the camera's 5~cm minimum range return nothing. The model's parameters and a mount error of up to
1.5$^\circ$ and 3~mm are drawn per episode. In 80\% of the frames, a synthetic background of a wall or a table and a
few boxes and balls is placed around the hand, never through the hand or the object, and held for 8 control steps. Of
the points inside a crop box that covers the fingers' reach and the longest rod held across the palm, 512 are sampled
at random. Each point carries its position about the box's center, in units of 10~cm, and its distance to the hand's
surface, computed from the hand's collision meshes posed at the joint readings, in units of 5~cm and capped at 1.

\textbf{Network.} A shared MLP with 64 and 128 units encodes each point. Eight learned queries, shifted by a projection
of the other observations, cross-attend to the point features in two pre-norm attention blocks with 4 heads, and the
flattened queries and the maximum over the points form the cloud's feature. The other observations, normalized by
running statistics, join this feature, and the result passes through a GRU with 256 units and an MLP of 512 and 256 units with
ELU activations, which reads the GRU's output beside the GRU's input. The student has 2.7M parameters.

\textbf{DAgger.} The student acts, and the frozen teacher labels every step with its action mean, which the student
regresses with a squared error. Each iteration collects 24 steps per environment and takes one gradient step through
the whole window, with a learning rate of $10^{-3}$ and a gradient-norm limit of 1. DAgger runs for 5k iterations.

\textbf{RL fine-tuning.} Starting from the distilled student and the critics of the teacher's final checkpoint, we
minimize
\begin{equation}
  \begin{split}
    L = {} & (1 - \beta)\, L_{\mathrm{PPO}} + 4\, (L_V^{\mathrm{obj}} + L_V^{\mathrm{hand}}) \\
           & + 0.1\, L_{\mathrm{bound}} + 10\, \beta\, \|\boldsymbol{\mu} - \boldsymbol{\mu}_T\|^2,
  \end{split}
\end{equation}
where $L_{\mathrm{PPO}}$ is the clipped surrogate with the advantage of Eq.~\ref{eq:mix}, $L_V$ are the two critics'
value losses, $L_{\mathrm{bound}}$ is the penalty on action means beyond $\pm 1$, and $\boldsymbol{\mu}$ and
$\boldsymbol{\mu}_T$ are the action means of $\pi_{\text{student}}$ and $\pi_{\text{teacher}}$. The critics read the
teacher's privileged observations without delays and first train alone for 50 iterations. Then $\beta$ falls from 1 by
1/300 per iteration to its floor of 0.9, and the adaptive learning rate starts once $\beta$ is below 0.95. The
exploration noise is held at a standard deviation of 0.1, so there is no entropy term. Each iteration collects 24 steps
per environment and takes 2 epochs of 8 minibatches, with an initial learning rate of $3 \times 10^{-4}$, a KL target
of 0.016, $\gamma = 0.99$, $\lambda = 0.95$, a clip ratio of 0.1 and a gradient-norm limit of 1. On the real hand, we
deploy the checkpoint after 9k iterations.

\section{Experimental Details}
\label{app:exp}

\subsection{Exp.~1: Real-World Experiment}
\label{app:exp1}
\textbf{Fixed-hand tasks.} Table~\ref{tab:app_real_tasks} gives the protocol of each fixed-hand task in
Table~\ref{tab:real}: how the object starts in the hand and what the teleoperator must achieve.

\begin{table*}[t]
  \centering
  \caption{The fixed-hand tasks of Exp.~1: how each object starts in the hand and what the teleoperator must achieve.}
  \label{tab:app_real_tasks}
  \small
  \begin{tabular}{@{}l>{\raggedright\arraybackslash}p{0.3\textwidth}>{\raggedright\arraybackslash}p{0.53\textwidth}@{}}
    \toprule
    Object & Start & Goal \\
    \midrule
    \multicolumn{3}{@{}l}{\emph{Hand upright}} \\
    Cube & One face up & That face down, a 180$^\circ$ flip \\
    Toothpick tube & A random grasp, with the logo toward the palm & The logo facing outward and upright \\
    String coil & A random grasp & The logo sticker facing outward and upright \\
    Screwdriver & A random grasp, with the logo toward the palm & The logo facing outward, with its text upright and
      reading from left to right, so that the screwdriver is horizontal \\
    Marker & A random grasp & Similar to the screwdriver: the logo facing outward and upright \\
    \midrule
    \multicolumn{3}{@{}l}{\emph{Hand palm down}} \\
    Sphere & In the hand & Upside down, a 180$^\circ$ flip \\
    Toothpick tube & A random grasp & The logo facing down \\
    String coil & The coil in the hand, with about 30~cm of string let out & The string fully retracted by turning the
      coil, while the teleoperator's other hand pulls the string's end lightly to keep it straight, so that the coil
      winds tightly \\
    Hammer & Held at the middle-front section of the handle & Turned by 180$^\circ$, then moved forward so that the hand
      holds the end of the handle in the standard grasp \\
    Socket wrench & The socket head up and close to the hand & Rotated and moved so that the head faces down and the
      hand holds the handle in the common grasp \\
    \bottomrule
  \end{tabular}
\end{table*}

\textbf{Arm tasks.} Table~\ref{tab:app_arm_tasks} gives the protocol of each task with the hand on the arm in
Table~\ref{tab:real}: how the object starts on the table and what the teleoperator must do.

\begin{table*}[t]
  \centering
  \caption{The arm tasks of Exp.~1: how each object starts on the table and what the teleoperator must do.}
  \label{tab:app_arm_tasks}
  \small
  \begin{tabular}{@{}l>{\raggedright\arraybackslash}p{0.3\textwidth}>{\raggedright\arraybackslash}p{0.53\textwidth}@{}}
    \toprule
    Object & Start & Task \\
    \midrule
    Apple & At a random position on the table & Pick it up, turn the wrist until the palm faces up, rotate the apple
      by 360$^\circ$ about the palm normal, and place it back on the table \\
    Hammer & On the table, resting on one face of its head, so that the handle is raised and easier to pick up & Pick
      it up, adjust it in the hand to hold the end of the handle, strike a cube with it, and place it back on the
      table \\
    Screwdriver & On the table, with its tip resting on a perforated board that holds the bolt, so that the shaft is
      raised and easier to pick up & Pick it up, fasten the bolt with it by two full turns, and place it back on the
      table \\
    \bottomrule
  \end{tabular}
\end{table*}

\textbf{Evaluation.} All success criteria are easy to judge from simple visual features, so we judge success by eye.
An episode fails when the object drops. We set no explicit time limit, since every episode either succeeded or
ended in a drop within about 60~s.

\subsection{Exp.~2: Motion Vocabulary}
\label{app:exp2}

\subsubsection{Gesture Resolution}
\label{app:exp2_res}
\textbf{Recording.} The teleoperator records all 14 rotation commands in one session with
the recorder of Sec.~\ref{sec:decoder}: $\pm N$, $\pm A$, $\pm B$ and the four axes 45$^\circ$ between them,
$\pm(A+B)/\sqrt{2}$, $\pm(A-B)/\sqrt{2}$, $\pm(N+B)/\sqrt{2}$ and $\pm(N-B)/\sqrt{2}$. Each recording follows a compact
object that the recorder rotates at a constant speed.
The session holds 80 recordings: 7 for each of $\pm N$, $\pm A$ and $\pm B$,
and 4 or 5 for each diagonal command. In total, it holds 26.7~min of recordings, with each recording lasting 20~s.

\textbf{Training and evaluation.} For each vocabulary of Table~\ref{tab:resolution}, we train the Intent Decoder's
network with its full recipe (Appendix~\ref{app:decoder}). The table reports the mean over five random draws of
four recordings per command, each scored by four-fold cross-validation. 
The full vocabulary's row is the deployed decoder's five-fold cross-validation on its own recordings
(Appendix~\ref{app:decoder}).

\textbf{Errors.} The prediction errors go to the closest commands. With 14 commands, 19.9\% of the windows are given a command
45$^\circ$ away and 16.4\% one 60$^\circ$ away, out of the 41.3\% wrong predictions. In contrast, with the current 6 commands, 2.0\% are given
a command 90$^\circ$ away and 3.8\% the opposite one.

\subsubsection{Vocabulary Sufficiency}
\label{app:exp2_suff}
\textbf{The system.} The reorientation task runs Isaac Lab in an asynchronous mode, with each
component as its own ROS~2 node: the simulator that stands in for the hand and its wrist camera,
the policy, the Intent Decoder or the keyboard, and the trial manager. The simulator adds the same noise and delays as
in the student's training.

\begin{figure}[t]
  \centering
  \includegraphics[width=\columnwidth]{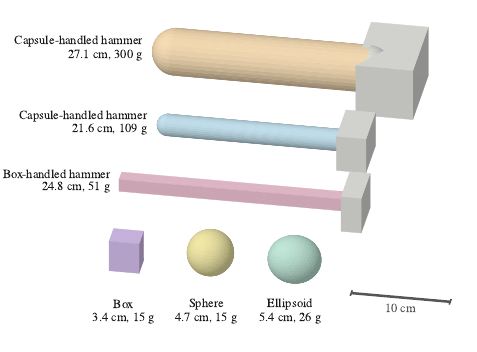}
  \caption{The six objects of the reorientation task in Exp.~2.}
  \label{fig:app_exp2_objects}
\end{figure}

\textbf{Objects and trials.} We use six objects of the training pool, shown in Fig.~\ref{fig:app_exp2_objects},
covering both object types, three of the pool's four compact shapes and both of its handle shapes.
Each trial's target turns the object by 50--90$^\circ$ from its start, with a median of 71$^\circ$, and moves it by at most 3~cm, with a median of 1.7~cm. 
A hammer's head stays on the
start's side, so the hammer's axis turns by at most 48$^\circ$.

\begin{figure*}[t]
  \centering
  \begin{minipage}[t]{0.52\textwidth}
    \vspace{0pt}
    \centering
    \includegraphics[width=\linewidth]{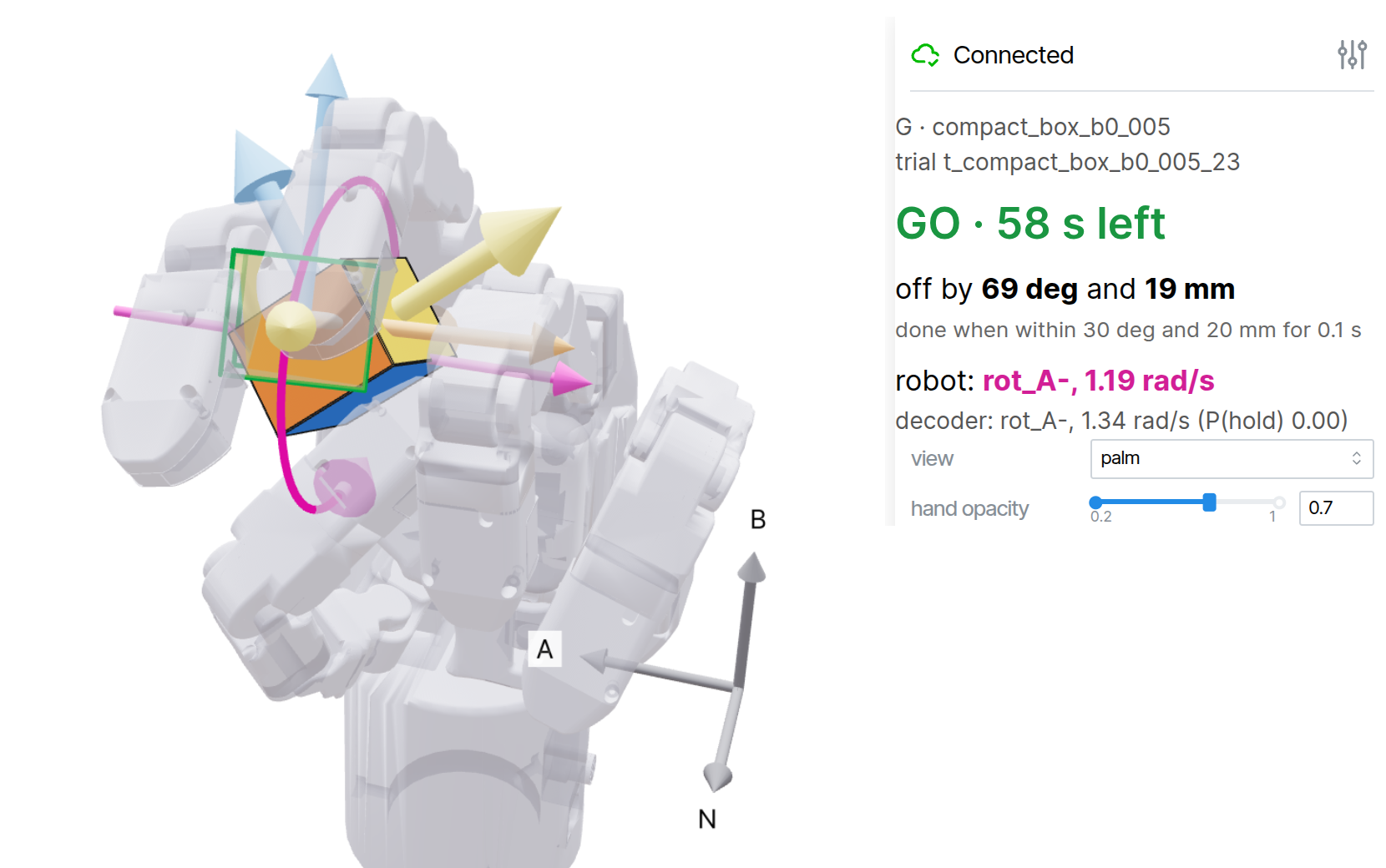}
    \caption{The teleoperator's interface in the reorientation task of Exp.~2.
    Left: the hand, the object with its faces colored by the object axis that they face, the target
    as a transparent ghost with a green outline, axis frames on the object and on the ghost, the command frame $(N, A,
    B)$, and, in magenta, the command that the student carries out, a rotation about $-A$. Right: the remaining time,
    the error to the target, the success rule, the robot's latched command and the decoder's reading.}
    \label{fig:app_exp2_ui}
  \end{minipage}\hspace{0.02\textwidth}%
  \begin{minipage}[t]{0.44\textwidth}
    \vspace{0pt}
    \centering
    \captionof{table}{The reorientation task of Exp.~2 per object: successful trials out of the trials counted, then
    all six objects' outcomes. The goal-pose baselines run with and without the privileged object pose. Drops include
    the trials whose object dropped before the start in all three runs.}
    \label{tab:app_exp2}
    \footnotesize
    \setlength{\tabcolsep}{3pt}
    \begin{tabular}{@{}lcccc@{}}
      \toprule
      & \multicolumn{2}{c}{\methodname} & \multicolumn{2}{c}{Goal-pose} \\
      \cmidrule(lr){2-3}\cmidrule(lr){4-5}
      Object & Glove & Keyboard & Pose & No pose \\
      \midrule
      Box & 14/29 & 17/30 & 22/30 & 1/29 \\
      Sphere & 26/30 & 25/30 & 28/30 & 3/30 \\
      Ellipsoid & 26/30 & 26/30 & 27/30 & 2/30 \\
      Box-handled hammer & 30/30 & 28/30 & 25/30 & 2/30 \\
      Capsule-handled, 21.6~cm & 30/30 & 29/30 & 28/30 & 8/29 \\
      Capsule-handled, 27.1~cm & 26/30 & 28/30 & 27/30 & 4/30 \\
      \midrule
      All & 152/179 & 153/180 & 157/180 & 20/178 \\
      Success & 85\% & 85\% & 87\% & 11\% \\
      Drops & 18 & 21 & 14 & 12 \\
      Timeouts & 9 & 6 & 9 & 146 \\
      Median time to success (s) & 6.6 & 9.5 & 0.8 & 1.7 \\
      \bottomrule
    \end{tabular}
  \end{minipage}
\end{figure*}

\textbf{Conditions.} With the glove (ours), the teleoperator's hand motion drives the Intent Decoder, and its latched commands drive the
student.
With the keyboard, keys give the same velocity
commands at one speed per motion family, training's medians: 0.95~rad/s for rotations, 28~mm/s for translations and
23.5~mm/s for pushes and pulls. 
The goal-pose baselines are students distilled
from the same teacher and fine-tuned with the same hybrid RL as ours. 
The one with the privileged object pose also observes the simulator's object pose through
SimToolReal's tracker model~\cite{kedia2026simtoolreal}: 0--9 control steps old on top of the camera's delay, with
1~cm of Gaussian position noise per axis and a rotation error of up to 5$^\circ$ about a random axis.
In all conditions, the hand goal is the bank grasp nearest the object pose expected after the commanded motion, since
the keyboard and goal-pose baselines have no live glove to take it from. Leaving out the glove's hand goal keeps the
comparison fair.

\textbf{Interface.} As the screenshot in Fig.~\ref{fig:app_exp2_ui} shows, the teleoperator watches a 3D view of
the current object and its target, and commands the student with either the glove or the keyboard.

\textbf{Success.} A trial holds the start for 1~s to settle before its time starts. It succeeds when the object stays
within 30$^\circ$ and 2~cm of the target for 0.1~s, and fails when the object drops or the time runs out: after 60~s,
or after 10~s for the goal-pose baseline with the object pose, which in our tests reached a target within 5~s or not
at all. A run is retried, up to three runs per trial, when the object
(1) drops before the time starts,
(2) drops within the first 0.5~s, or
(3) already lies within 30$^\circ$ and 2~cm of the target when the time starts.
A trial whose three runs all fail in this way is left out. This leaves 179 counted trials with the glove and 178 with the goal-pose baseline without the object
pose, instead of 180.
The same teleoperator runs all operated trials, each object's 30 in a shuffled order. 
We report the success rate and the median
time to success, and Table~\ref{tab:app_exp2} gives them per object, with the drops and the timeouts.

\subsection{Exp.~3: Intent Decoder Design}
\label{app:exp3}
\textbf{Recordings.} The evaluation replays the 262 held-out recordings of Appendix~\ref{app:decoder}, 39.5~min of
hand motion that no decoder, teacher or student trained on. Each recording gives, at every frame $t$, the hand motion
$\mathbf{h}_t$, the command shown to the teleoperator, $\mathbf{c}^*_t = (\boldsymbol{\omega}^*_t, \mathbf{v}^*_t)$, and the retargeted hand pose
$\mathbf{g}^{\mathrm{hand}}_t$. Each decode comes from the decoder trained without the recording's fold.

\textbf{Designs.} \emph{Structured (ours).} The Intent Decoder predicts $(m_t, s_t, \psi_t)$ from
$\mathbf{h}_{t - T_{\mathrm{hist}} : t}$. These predictions give $\mathbf{c}_t$, and the latching rule turns $\mathbf{c}_t$ into
$\bar{\mathbf{c}}_t$.
\emph{Continuous.} The same network, data, folds and training, with a head that regresses the twist
$\hat{\mathbf{c}}_t = (\hat{\boldsymbol{\omega}}_t, \hat{\mathbf{v}}_t)$ in the $(N, A, B)$ frame directly, with
the squared error to $\mathbf{c}^*_t$ as the loss.
We snap $\hat{\mathbf{c}}_t$
to the nearest vocabulary command, and the latching rule then turns the snapped commands into $\bar{\mathbf{c}}_t$.
\emph{Implicit.} No decoder and no latching: $\pi_{\text{student}}$ reads the last 1.4~s of hand motion through an
encoder with the decoder's convolutional layers, along with
$\mathbf{g}^{\mathrm{hand}}_t$. The encoder trains together with the student, without a label loss. We distill this
student from the same teacher with the same DAgger recipe on the training recordings, with the teacher following
$\mathbf{c}^*_t$ and $\mathbf{g}^{\mathrm{hand}}_t$ as in the other designs' distillation.
All three designs go through the same distillation and RL fine-tuning.

\textbf{Evaluation.} We run 1024 environments for 1800 control steps (30~s). Each environment holds an object of
the training pool and replays the held-out recordings of its object's type. $\pi_{\text{student}}$ sees
$\bar{\mathbf{c}}_t$ from the decoder and $\mathbf{g}^{\mathrm{hand}}_t$, or the hand motion for the implicit design,
while we judge the object's motion against $\mathbf{c}^*_t$. The progress is the object's travel along the shown
motions divided by their commanded travel: for a shown command that lasts a duration $T$, the translation progress is the
object's displacement along $\mathbf{v}^*_t$ divided by $\|\mathbf{v}^*_t\|\cdot T$, and the rotation
progress is its rotation about the axis of $\boldsymbol{\omega}^*_t$ divided by
$\|\boldsymbol{\omega}^*_t\|\cdot T$. Both are averaged over all commands, weighted by their commanded travel.
The holds are the share of 64-step hold commands after which the object is within 0.1~rad and
1~cm of its pose at the command's start. A drop is the object falling more than 0.5~m from the hand, and we report
the drops per 600 control steps (10~s) of one environment.

\subsection{Metrics of Exp.~4 and Exp.~5}
\label{app:exp45}
In Exp.~4 and Exp.~5, an arrival is a goal of the any-grasp-to-any-grasp task reached under the rule of
Appendix~\ref{app:teacher}: once its $H = 64$ steps have passed, the object is within 0.1~rad and 1~cm of the object goal
and every fingertip within 3~cm (6~cm for the thumb) of the hand goal. A drop is the object moving more than 0.5~m
from the hand, which ends the episode. We count both per 600 control steps (10~s) of one environment. The arrivals
per drop in Exp.~4 are the arrivals divided by the drops. The fingertip error in Exp.~5 is the mean distance of the
five fingertips to their goal positions at an arrival, and we report its median over all arrivals except those of
finger gestures.

\end{document}